\documentclass[pdflatex,sn-mathphys-ay, iicol]{sn-jnl}

\usepackage{graphicx}
\usepackage{multirow}
\usepackage{amsmath,amssymb,amsfonts}
\usepackage{amsthm}
\usepackage{mathrsfs}
\usepackage[title]{appendix}
\usepackage{xcolor}
\usepackage{textcomp}
\usepackage{manyfoot}
\usepackage{booktabs}
\usepackage{subcaption}
\usepackage{algorithm}
\usepackage{algorithmicx}
\usepackage{algpseudocode}
\usepackage{listings}

\theoremstyle{thmstyleone}

\theoremstyle{thmstyletwo}

\theoremstyle{thmstylethree}

\begin{document}

\title[Mitigating Dimensional Bottlenecks in Hybrid Quantum Vision Transformers]{Mitigating Dimensional Bottlenecks in Hybrid Quantum Vision Transformers for Medical Image Classification}

\author*[1]{\fnm{Carlos} \sur{Ribes-García}}\email{carlos.ribes@uv.es}
\author[1]{\fnm{Yolanda} \sur{Vives-Gilabert}}\email{yolanda.vives@uv.es}
\author[1,2]{\sur{José D.} \fnm{Martín-Guerrero} }\email{jose.d.martin@uv.es}

\affil*[1]{\orgdiv{IDAL, Department of Electronic Engineering}, \orgname{Universitat de València}, \orgaddress{\street{Avgda. Universitat}, \city{Burjassot}, \postcode{46100}, \state{Valencia}, \country{Spain}}}

\affil[2]{\orgdiv{Valencian Graduate School and Research Network of Artificial Intelligence (ValgrAI)}, \postcode{46011}, \state{Valencia}, \country{Spain}}

\abstract{
Integrating Variational Quantum Circuits (VQCs) into classical neural networks offers theoretical expressivity advantages but is severely constrained by the dimensional bottlenecks of noisy intermediate-scale quantum (NISQ) devices. Scaling qubits to match standard Transformer embedding dimensions creates intractable computational overhead. In this paper, we systematically evaluate VQC substitutions for standard linear layers within a Vision Transformer (ViT) backbone on three MedMNIST benchmarks (Derma, Breast and Tissue), comparing every hybrid configuration with a classical counterpart of the same architecture over 30 independent runs. We further evaluate two structural modifications for managing the dimensional bottleneck: (1) attention-based filtering of non-salient patches, and (2) a Q-Stride architecture that processes the slices of a widened bottleneck with a shared shallow VQC. Under these matched conditions, shallow VQCs match the classical layer in almost every configuration and never significantly exceed it; however, circuits without trainable parameters perform almost as well, and entangling layers bring no measurable benefit, indicating that the classical projections around the circuit carry most of the learning. Attention filtering halves the number of tokens, and of circuit evaluations, at no measurable cost on two of the three datasets and costs about 0.3 AUC points on the third (Tissue). Q-Stride improves the AUC on TissueMNIST, but the classical counterpart improves comparably, so the gain stems from the widened classical projection rather than from the quantum layer. These results support shallow VQCs as drop-in replacements for classical layers under NISQ constraints, while showing that, at the scales studied, the benefits of both modifications are classical.
}


\maketitle

\section{Introduction}\label{sec:intro}
Vision Transformers (ViTs)~\citep{Dosovitskiy2021,Han2023} achieve state-of-the-art performance on image
recognition by decomposing inputs into tokenized patches and modeling long-range global
relationships via multi-head self-attention~\citep{vaswani2017attention}. Their remarkable
expressivity associated with the large classical embedding dimensions required for competitive
accuracy pose a fundamental integration challenge for near-term Quantum Machine Learning (QML).
Quantum processors in the Noisy Intermediate-Scale Quantum (NISQ) era~\citep{Preskill2018}
support only tens to hundreds of qubits, a count that is many orders of magnitude below the
embedding dimensions routinely used in classical vision models.

While QML offers theoretical advantages through computation in exponentially large Hilbert
spaces~\citep{Biamonte2017,Schuld2019,Havlicek2019,PeralGarcia2024}, realizing these advantages in
practice relies on Variational Quantum Circuits (VQCs)~\citep{Cerezo2021,Benedetti2019}—parameterized
quantum circuits optimized by classical gradient descent. Applied to image classification, early
quantum neural networks~\citep{Henderson2020}, including quantum convolutional neural
networks~\citep{Cong2019,Hur2022}, and hybrid architectures~\citep{Mari2020,Landman2022} demonstrated
proof-of-concept results. More recent work has extended this paradigm to sequence models, replacing
the linear transformations inside recurrent cells with VQCs~\citep{Chen2022}, and to the Transformer
architecture, with Quantum Vision Transformers (QViTs)~\citep{Cherrat2024} replacing attention and
multilayer perceptron (MLP) sublayers with parameterized circuits, quantum self-attention mechanisms and quantum Transformer
models~\citep{Li2024,Shi2025,Khatri2024}, and hybrid designs that delegate only selected components
to the quantum circuit, such as the attention-coefficient computation in HQViT~\citep{Zhang2025} or a
single value projection in QASA~\citep{Chen2026}. Yet
these models frequently encounter severe scaling limitations: standard classical-to-quantum
embeddings either require an unfeasible qubit count or mandate aggressive classical bottlenecking.

This bottlenecking introduces a fatal dichotomy. Reducing dimensionality prior to the quantum layer
either destroys spatial representations entirely, or it confines the circuit to an information-sparse
subspace where the exponential expressivity of quantum computation cannot be exploited. Moreover,
deep and highly constrained quantum circuits are prone to vanishing gradients—a phenomenon formally
characterized as {barren plateaus}~\citep{McClean2018}—which fundamentally paralyzes
optimization. The severity of this landscape pathology has been further quantified in recent
theoretical work~\citep{Cerezo2025}, establishing it as one of the principal obstacles to scalable
quantum neural network training.

To mitigate these challenges, the broader community has explored complementary optimizations in
both the classical and quantum domains. On the classical side, the quadratic complexity of
self-attention has motivated efficient ViT variants: data-efficient training strategies such as
DeiT~\citep{Touvron2021} and dynamic token pruning methods such as DynamicViT~\citep{Rao2021}
demonstrate that not all patches contribute equally to downstream predictions. In the QML domain,
the hardware-aware gradient computation infrastructure provided by frameworks such as
PennyLane~\citep{Bergholm2018} has made hybrid quantum-classical optimization practically
tractable. Nevertheless, most existing QViT models apply quantum layers to heavily bottlenecked
vectors, sacrificing critical image resolution and failing to exploit the full representational
capacity of the quantum device.

Because matching standard embedding dimensions is computationally intractable on NISQ hardware,
our methodology modifies a standard ViT backbone~\citep{Dosovitskiy2021} to accommodate VQC
substitutions without catastrophic information loss. We evaluate this approach on established
medical imaging benchmarks from the MedMNIST~\citep{MedMNIST2023} collection, where high-resolution
feature discrimination is crucial. Our overarching objective is twofold: first, to determine whether shallow VQCs can replace
classical dense layers without loss when every hybrid model is compared with a classical counterpart
of the same architecture, a control shown to be essential in recent work~\citep{Chen2026}; second, to
evaluate two architectural modifications for managing high-dimensional classical data within
stringent quantum constraints, and to establish whether their effects stem from the quantum layer or
from the surrounding classical architecture.

Rather than relying on arbitrary downsampling, we introduce a dual-pronged approach targeting both
spatial and channel bottlenecks: attention-based filtering of non-salient patches, which shortens the
token sequence, and a Q-Stride architecture, which processes the slices of a widened bottleneck with a
shared shallow VQC. By evaluating these strategies on three medical imaging benchmarks, we show that,
under matched conditions, VQCs perform on par with standard dense layers in almost every
configuration and never significantly better, and that the gains obtained from both modifications are
shared by the classical counterpart, so that they stem from the classical architecture rather than
from the quantum layer.

The remainder of the paper is organized as follows. Section~\ref{sec:methodology} describes the architectures used in this study. Section~\ref{sec:exp} details the experimental setup, while Section~\ref{sec:results} presents and discusses the results. Finally, Section~\ref{sec:conclusion} draws conclusions from this research and outlines directions for future work.

\section{Architectures}\label{sec:methodology}

To mitigate the dimensional bottlenecks inherent in near-term quantum hardware, our architecture modifies a standard ViT by replacing the classical MLP block with a Variational Quantum Circuit (VQC) implemented via PennyLane~\citep{Bergholm2018}. To optimize this integration, we systematically evaluate three architectural modifications:
\begin{enumerate}
    \item {Attention-Based Patch Filtering:} An explicit filtering mechanism that leverages classical attention scores to discard non-salient patches, thereby minimizing sequence length and easing the spatial quantum processing bottleneck.
    \item {Q-Stride Architecture:} A parallelization strategy that slices a widened classical channel embedding and routes the slices through parallel VQCs with shared parameters, widening the bottleneck without increasing the qubit count of each circuit.
    \item {The Combined Approach:} The joint application of spatial patch filtering and channel-wise Q-Stride routing.
\end{enumerate}

\subsection{Baseline Hybrid ViT}
Our Baseline Hybrid ViT follows the canonical ViT backbone~\citep{Dosovitskiy2021}, modified exclusively
in its feed-forward sublayer to host the VQC.
An input image with $C$ channels, height $H$, and width $W$, $\mathbf{x} \in \mathbb{R}^{C \times H \times W}$, is first partitioned into non-overlapping
patches of size $P \times P$ via a strided sliding-window unfolding operation, yielding a sequence of
$N = HW/P^2$ flattened patch tokens, each of raw dimension $C P^2$.
A shared linear projection $\mathbf{W}_{e} \in \mathbb{R}^{CP^2 \times D}$ maps every token
to a common embedding dimension $D$.
A learnable classification (\texttt{[CLS]}) token $\mathbf{c} \in \mathbb{R}^{D}$ is prepended, and
sinusoidal positional embeddings $\mathbf{E}_{pos} \in \mathbb{R}^{(N+1) \times D}$ are added
before an initial dropout layer, yielding the token matrix
$\mathbf{Z}^{(0)} \in \mathbb{R}^{(N+1) \times D}$.

\begin{figure*}
    \centering
    \includegraphics[width=0.85\linewidth]{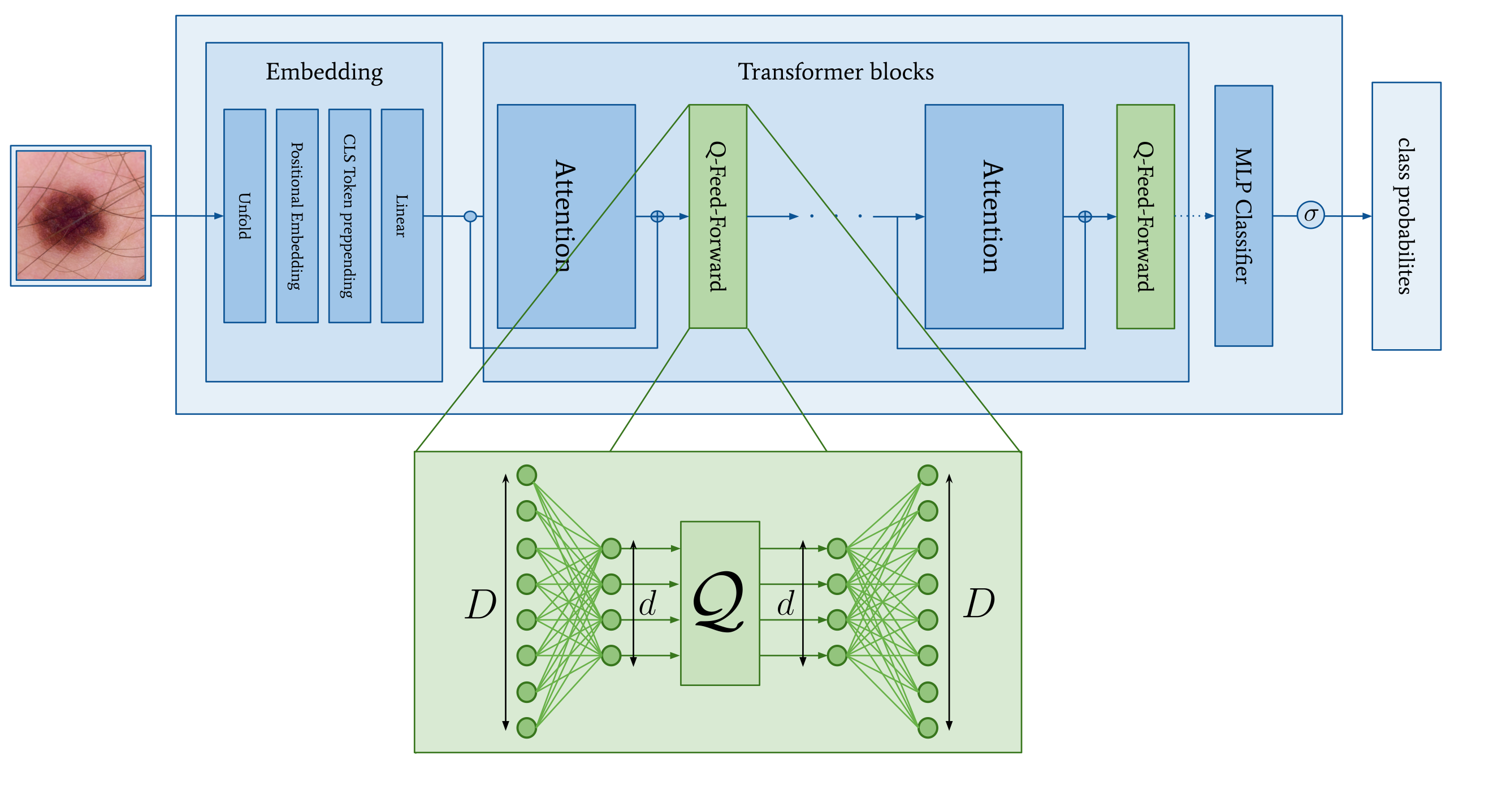}
    
    \caption{Architecture of the proposed hybrid quantum Vision Transformer. Each transformer block combines multi-head self-attention with a quantum feed-forward (Q-FFN) sub-layer. Inset: the Q-FFN replaces the standard MLP with a bottleneck--VQC--expansion scheme, in which each token embedding is projected from $D$ to $d \ll D$ dimensions, processed by a $d$-qubit variational quantum circuit $\mathcal{Q}(\cdot;\boldsymbol{\theta})$, and projected back to $D$ dimensions.}
    \label{fig:hybrid_vit}
\end{figure*}

This sequence is then passed through $L$ stacked {Hybrid Transformer Blocks}
(Figure~\ref{fig:hybrid_vit}), in which the Q-FFN projects each token embedding
$\mathbf{z} \in \mathbb{R}^D$ down to $d$ dimensions ($d \ll D$) via $\mathbf{W}_1$,
processes it through a $d$-qubit VQC $\mathcal{Q}(\cdot\,;\boldsymbol{\theta})$, and
re-expands to $D$ via $\mathbf{W}_2$; both sub-layers use pre-norm LayerNorm, dropout,
and residual connections, with the \texttt{[CLS]} token prepended before the first block
and extracted after the last for classification.
Each block $\ell \in \{1,\dots,L\}$ applies two sub-layers in sequence, each wrapped with a
pre-norm LayerNorm and a residual connection:
\begin{enumerate}
    \item {Multi-Head Self-Attention (MHA):} Standard scaled dot-product attention with
          $H$ heads, projecting queries, keys, and values with learned matrices
          $\mathbf{W}^Q, \mathbf{W}^K, \mathbf{W}^V \in \mathbb{R}^{D \times D}$, followed by an
          output projection $\mathbf{W}^O$, post-dropout (D), and a residual addition:
          \begin{equation}
              \hat{\mathbf{Z}}^{(\ell)} = \mathbf{Z}^{(\ell-1)} +
              \text{D}\!\left(\text{MHA}\!\left(\mathbf{Z}^{(\ell-1)}\right)\right).
          \end{equation}
    \item {Quantum Feed-Forward (Q-FFN):} The critical hybrid component, which replaces
          the standard two-layer MLP with the bottleneck-VQC-expansion scheme illustrated in
          Figure~\ref{fig:hybrid_vit}, analogous to the dressed quantum circuits used in
          hybrid transfer learning~\citep{Mari2020}:
          \begin{equation}
              \mathbf{Z}^{(\ell)} = \hat{\mathbf{Z}}^{(\ell)} +
              \text{D}\!\left(\sigma\!\left(
              \mathbf{W}_{2}\,\mathcal{Q}\!\left(f_{\downarrow}(\hat{\mathbf{Z}}^{(\ell)});\,\boldsymbol{\theta}\right)
              \right)\right),
          \end{equation}
          where $f_{\downarrow}(\cdot) = \mathbf{W}_{1}(\cdot)$ denotes the classical linear
          bottleneck $\mathbf{W}_{1} \in \mathbb{R}^{D \times d}$ (with $d \ll D$),
          $\mathcal{Q}(\cdot\,;\boldsymbol{\theta})$ is the $d$-qubit VQC,
          and $\mathbf{W}_{2} \in \mathbb{R}^{d \times D}$ re-expands the quantum
          output back to the original embedding dimension.
          The non-linearity $\sigma_{\mathrm{GELU}}$ uses a learnable tanh-approximated GELU
          with trainable amplitude, slope, and bias parameters.
\end{enumerate}

After $L$ blocks, a final layer normalization is applied to the full sequence, the \texttt{[CLS]}
token representation $\mathbf{z}^{(L)}_{\texttt{CLS}} \in \mathbb{R}^D$ is extracted, and a
two-layer classification head---a linear projection $\mathbf{W}_{cls} \in \mathbb{R}^{D \times C_{out}}$
followed by a second trainable layer ---produces
the final $C_{out}$-dimensional class logits.

\begin{figure}[h]
    \centering
    \includegraphics[width=1\linewidth]{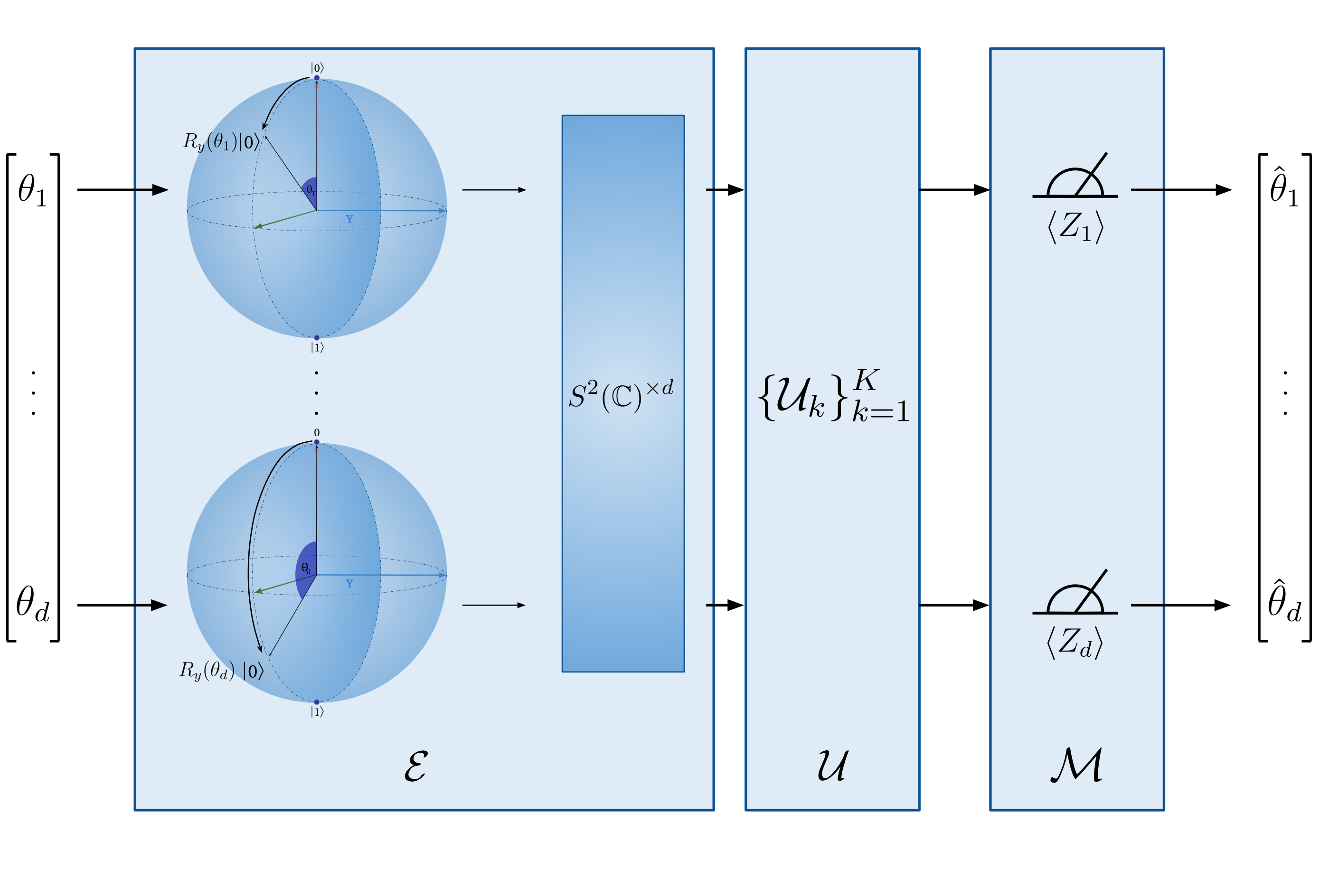}
    \caption{Baseline VQC architecture. Inputs are angle-encoded as $R_Y(\theta_i)\lvert 0\rangle$ with $\theta_i = \pi x_i$ ($\mathcal{E}$); $K$ variational layers $\{\mathcal{U}_k\}_{k=1}^{K}$, each with trainable U3 rotations and CRX/CNOT entanglers in a cyclic chain ($\mathcal{U}$); outputs are Pauli-$Z$ expectations $\hat{\theta}_i = \langle Z_i\rangle$ ($\mathcal{M}$).}
    \label{fig:baseline_qvc}
\end{figure}

Our proposed VQC consists of a fixed, alternating sequence of trainable single-qubit rotation layers (U3) and two-qubit entangling operations (CRX or CNOT), as depicted in Figure~\ref{fig:baseline_qvc}, following the layered design of circuit-centric quantum classifiers, which alternate single-qubit rotations with cyclically arranged controlled gates~\citep{Schuld2020}. Classical inputs are angle-encoded through single-qubit $R_Y$ rotations, a choice that determines the frequency spectrum, and hence the expressive power, of the functions the circuit can represent~\citep{Schuld2021}. Each U3 gate applies a three-parameter $\mathrm{Rot}(\theta, \phi, \omega)$ rotation to its qubit, and the circuit yields a $d$-dimensional real-valued output vector of Pauli-$Z$ expectation values $\langle Z_i \rangle$. In the notation used throughout subsequent tables, $n{\cdot}\mathrm{U3} + m{\cdot}\mathrm{CRX}_{\pi/3}$ denotes $n$ trainable rotation layers interleaved with $m$ fixed-angle entangling layers, whereas $\mathrm{CRX}_{\theta}$ denotes fully trainable entangling gate angles.

The entangling layers utilizes a strict cyclic chain-graph connectivity. In this topology, each qubit $i$ acts as the control for a parameterized rotation on adjacent qubit $i+1$, with the final qubit in the register wrapping around to target qubit $0$. Circuits combining single-qubit rotation layers with ring-connected controlled rotations of this kind are among the templates whose expressibility and entangling capability have been systematically benchmarked~\citep{Sim2019}. This localized connectivity keeps the circuit shallow.

\subsection{Attention-based Patch Filtering}\label{subsec:filtering}
To reduce the computational burden on the VQC, we introduce an entropy-weighted attention-filtering mechanism. Instead of processing all $N$ patches or relying solely on a naive \texttt{[CLS]} token heuristic, we aggregate the classical self-attention weights from the preceding Multi-Head Attention (MHA) block to select the top-$k$ most salient patches.

Let $N_h$ be the total number of attention heads, and let $\mathbf{A}^{(h)} \in \mathbb{R}^{N \times N}$ denote the attention matrix for the $h$-th head. The localized salience score for patch $i$ within head $h$ is computed by marginalizing the attention weights across all source tokens $j$:
\begin{equation}
    s_i^{(h)} = \sum_{j=1}^{N} \mathbf{A}_{j, i}^{(h)}
\end{equation}

To robustly aggregate these multi-head scores, we introduce an entropy-based weighting scheme. Let $H^{(h)}$ represent the Shannon entropy of the attention distribution for head $h$. Heads with lower entropy exhibit sharper, more confident attention mappings, whereas higher entropy indicates uninformative, uniform distributions. We define the weight $w_h$ strictly proportional to the inverse entropy:
\begin{equation}
    w_h = \frac{(H^{(h)})^{-1}}{\sum_{m=1}^{N_h} (H^{(m)})^{-1}}
\end{equation}

The final, global salience score $s_i$ for patch $i$ is calculated as the entropy-weighted sum across all heads:
\begin{equation}
    s_i = \sum_{h=1}^{N_h} w_h s_i^{(h)}
\end{equation}
We then define the filtering operation as:
\begin{equation}
    \mathcal{I}_{salient} = \text{argtop}_k (\{s_1, s_2, \dots, s_N\})
\end{equation}
\begin{equation}
    \tilde{\mathbf{Z}} = \mathbf{Z}_{\mathcal{I}_{salient}} \in \mathbb{R}^{k \times D}
\end{equation}

\begin{figure*}[h]
    \centering
    \includegraphics[width=1\textwidth]{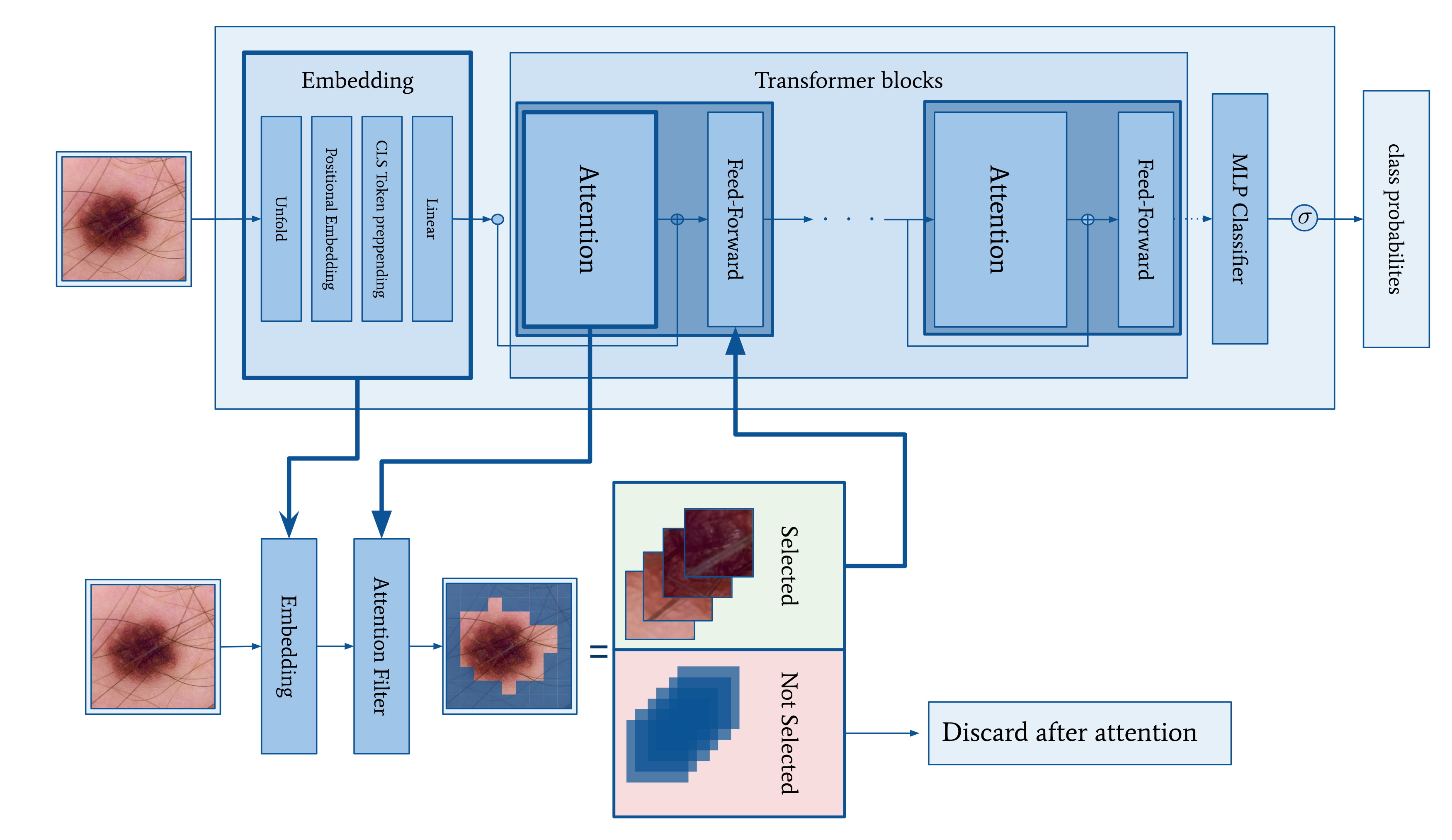}
    \caption{Attention-based patch filtering of representative inputs. The original $28{\times}28$ image is embedded to compute an entropy-weighted salience map derived from attention scores. Only the top-$k$ patches are retained for the VQC feed-forward layer.}

    \label{fig:patch_filtering}
\end{figure*}

By dropping $N-k$ less-informative background patches based on this high-confidence signal, we drastically reduce the sequence length. The aim is for the feed-forward sub-layer, and hence the VQC, to process only the most informative regions of the image (e.g., the core lesion in a dermatoscopic scan). An example of the resulting patch selection is shown in Figure~\ref{fig:patch_filtering}: the salience map (center column) encodes the per-patch score $s_i = \sum_h w_h s_i^{(h)}$ with brighter regions indicating higher salience, where $w_h$ is the inverse-entropy head weight; patches falling below the salience threshold are permanently discarded, reducing the sequence length from $N$ to $k$ for the remainder of that block. The mechanism thereby acts as an unsupervised spatial filter, whose benefit depends on how spatially concentrated the diagnostic signal is (Section~\ref{sec:res_filter}).

\subsection{Q-Stride Architecture}
\label{subsec:qstride}

The dimensional bottleneck in hybrid quantum-classical architectures presents a fundamental problem. A single VQC of dimension $d$ applied to an embedding of size $D \gg d$ requires an aggressive classical projection $\mathbf{W}_1 \in \mathbb{R}^{D \times d}$ that discards the majority of channel information. Widening the VQC to $D$ qubits is computationally intractable on near-term hardware: both the classical simulation cost (which scales as $\mathcal{O}(2^D)$ in state-vector simulation) and the susceptibility to barren plateaus, where gradient variance decays exponentially with qubit count in globally entangled circuits~\citep{McClean2018}, make this approach infeasible.

The Q-Stride architecture mitigates this problem by {channel-wise parallelization}: rather than processing the full $D$-dimensional vector through a single $D$-qubit circuit, the embedding is first projected from $D$ to $S \cdot d$ dimensions by a classical linear layer $\mathbf{W}_1 \in \mathbb{R}^{D \times Sd}$, and then partitioned into $S$ non-overlapping contiguous slices, each of dimension $d$. Formally, the expanded intermediate representation is:
\begin{equation}
    \mathbf{z}_{in} = \mathbf{W}_1 \hat{\mathbf{z}} = \bigl[\mathbf{z}^{(1)},\, \mathbf{z}^{(2)},\, \dots,\, \mathbf{z}^{(S)}\bigr], \quad \mathbf{z}^{(i)} \in \mathbb{R}^d
\end{equation}
where $\hat{\mathbf{z}} \in \mathbb{R}^D$ is the pre-normalized token. Each slice is independently normalized via a shared layer normalization before quantum processing. A single $d$-qubit VQC $\mathcal{Q}(\,\cdot\,;\boldsymbol{\theta})$ with parameter vector $\boldsymbol{\theta}$ is then applied to all $S$ slices simultaneously. Crucially, the circuit shares parameters across strides, so the total number of quantum parameters does not grow with $S$:
\begin{equation}
    \mathbf{y}^{(i)} = \mathcal{Q}(\mathbf{z}^{(i)};\, \boldsymbol{\theta}), \quad i = 1, \dots, S
\end{equation}
In practice, all $S$ slices across all tokens in a mini-batch are merged into a single flat batch $[S \cdot B \cdot M, d]$ and evaluated in a single vectorized forward pass, after which the outputs are reshaped back. This batched execution strategy makes Q-Stride computationally equivalent to running a single VQC on a longer sequence and is essential for maintaining tractable training throughput under classical simulation. The slice outputs are then concatenated along the channel dimension and projected back to the original embedding space:

\begin{equation}
    \begin{aligned}
        \mathbf{z}_{\mathrm{out}} &= \mathbf{W}_2 \bigl[\mathbf{y}^{(1)},\, \mathbf{y}^{(2)},\, \dots,\, \mathbf{y}^{(S)}\bigr]^{\top} \in \mathbb{R}^{D}, \\
        \mathbf{W}_2 &\in \mathbb{R}^{D \times Sd}
    \end{aligned}
\end{equation}
followed by a trainable GELU activation and residual connection as described in Section~\ref{sec:methodology}.

\subsubsection{Theoretical justification.}
The Q-Stride design rests on two properties. First, it widens the bottleneck without enlarging the circuits: each circuit keeps $d$ qubits and a shallow depth $G$, so that its simulation cost and, on hardware, its exposure to gate errors do not grow with $S$. Barren plateaus~\citep{McClean2018,Cerezo2025} would become a concern only if the circuits themselves were widened to many more qubits; at the $d \le 6$ qubits used here, they play no practical role. Second, the parameter-sharing across strides introduces an inductive bias: all $S$ VQC instances apply the same quantum feature transformation, which may act as an implicit regularizer when the signal distribution across channel segments is approximately stationary.

The Q-Stride modification further confers a hardware-aware advantage. On a native Quantum Processing Unit (QPU), the simulation cost per gate is determined by physical decoherence and gate fidelity, not by state-vector exponential growth. As formalized later, in Eq.~(\ref{FLOPs}), the QPU forward-pass cost of Q-Stride scales as $\mathcal{O}(S \cdot G \cdot \mathcal{S})$—linear in both the stride count and the number of measurement shots—rather than exponential in $d$. Consequently, raising $S$ to widen the bottleneck incurs only a linear overhead. The per-stride circuit depth $G$ and qubit count $d$ are kept low precisely to minimize gate error accumulation and decoherence on NISQ devices, where circuit reliability degrades sharply with depth~\citep{Preskill2018}.

\begin{figure*}[h]
    \centering
    \begin{subfigure}[b]{0.475\textwidth}
        \centering
        \includegraphics[width=\textwidth]{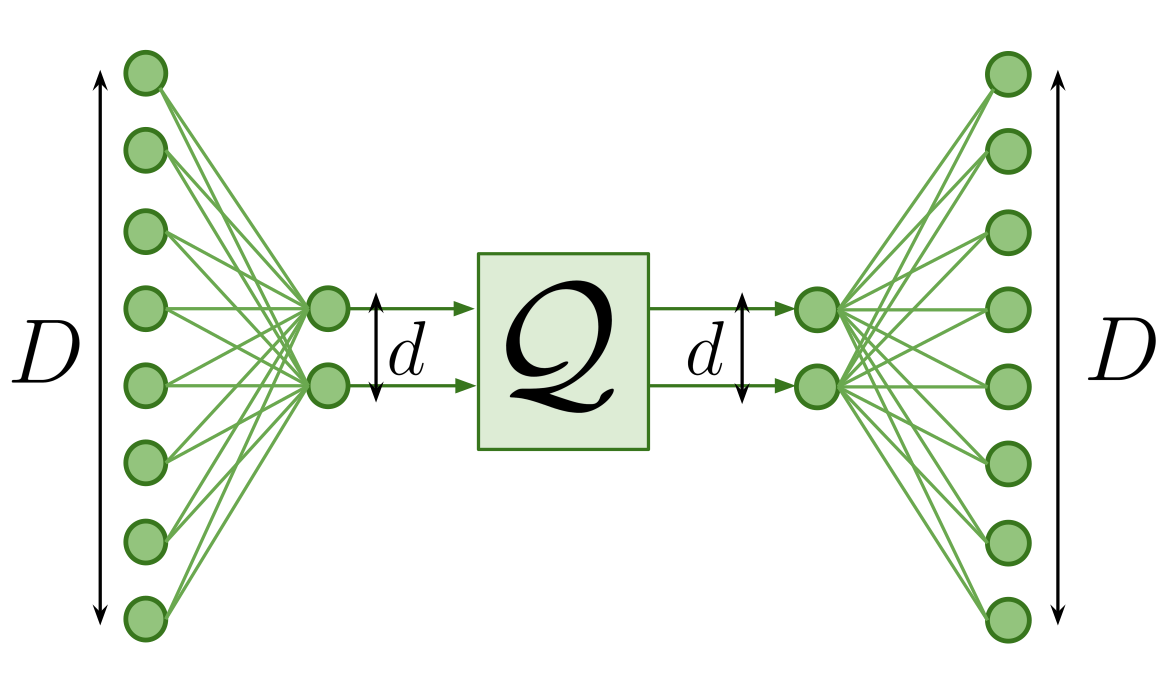}
        \caption{Baseline ($S=1$, no stride).}
        \label{fig:qstride1}
    \end{subfigure}%
    \hfill
    \begin{subfigure}[b]{0.475\textwidth}
        \centering
        \includegraphics[width=\textwidth]{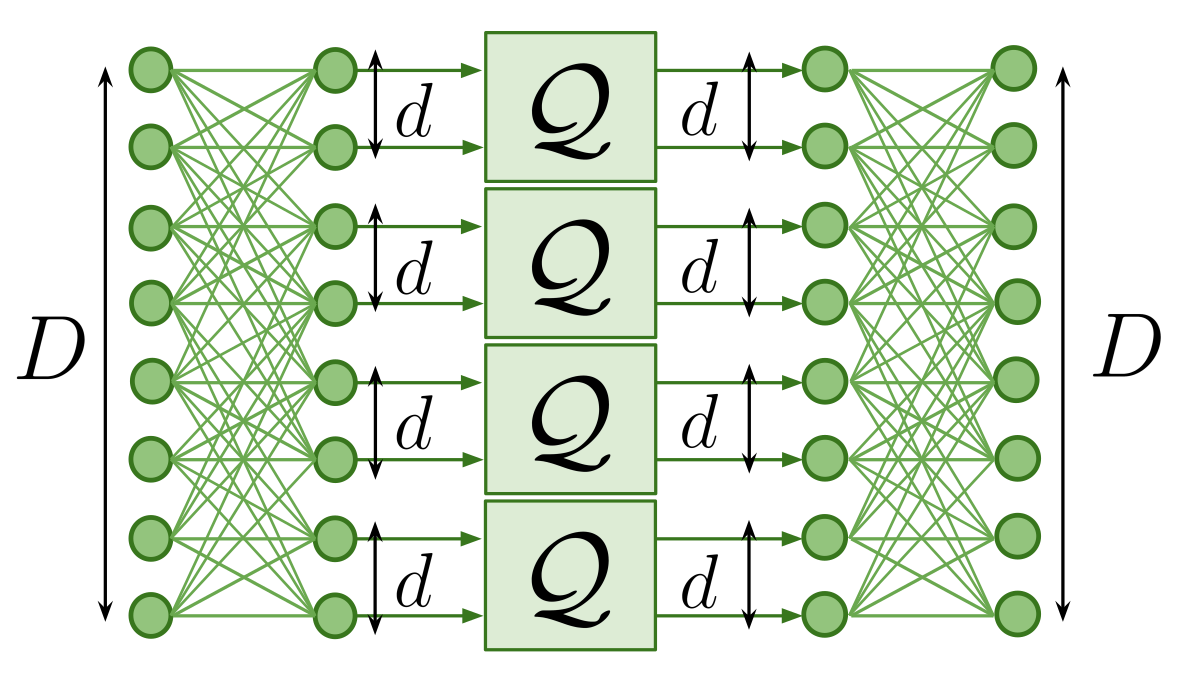}
        \caption{Parallelized Q-Stride ($S=4$).}
        \label{fig:qstride4}
    \end{subfigure}
    \caption{Q-Stride feed-forward network: (a)~baseline $S{=}1$ (single VQC) vs.\ (b)~parallelized $S{=}4$ (four shared-parameter VQC instances).}
    \label{fig:qstride}
\end{figure*}

The complementary architectural diagram is shown in Figure~\ref{fig:qstride}, contrasting the single-VQC baseline ($S=1$) with the parallelized configuration ($S=4$); in both cases the input token is first expanded by $\mathbf{W}_1$ to $S{\cdot}d$ dimensions before VQC processing and re-projected to $D$ by $\mathbf{W}_2$. In the baseline case (Figure~\ref{fig:qstride}(a)), no channel slicing is applied: the $D$-dimensional token embedding is projected to $d$ dimensions by $\mathbf{W}_1 \in \mathbb{R}^{D \times d}$, processed by a single $d$-qubit VQC, and re-expanded to $D$ by $\mathbf{W}_2 \in \mathbb{R}^{d \times D}$, recovering the standard bottleneck-VQC-expansion scheme of Section~\ref{sec:methodology}. In the parallelized configuration (Figure~\ref{fig:qstride}(b)), the $D$-dimensional embedding is first projected to $4d$ dimensions by $\mathbf{W}_1 \in \mathbb{R}^{D \times 4d}$ and then partitioned into four contiguous slices of dimension $d$; each slice is processed by the same shared $d$-qubit VQC (parameter-sharing across strides), and the four outputs are concatenated to form a $4d$-dimensional vector that is re-projected to $D$ by $\mathbf{W}_2 \in \mathbb{R}^{4d \times D}$, thereby recovering full embedding dimensionality while keeping each individual VQC call at $d$ qubits. In both cases, the total quantum parameter count is identical since the VQC is parameter-shared across strides; only the classical projection weights scale with $S$. More generally, for $S > 1$, each of the $S$ VQC instances processes a different slice of the projected feature space, and $\mathbf{W}_2$ restores the full embedding dimensionality $D$. The initial projection nevertheless remains lossy whenever $Sd < D$, which holds for every configuration evaluated in this paper (in particular, $Sd \le D/2$ for all datasets and strides): increasing $S$ widens the bottleneck from $d$ to $Sd$ dimensions through the classical projections, while each circuit keeps $d$ qubits.

\subsection{Combined Approach}
\label{subsec:combined}

The Attention-Based Patch Filtering and Q-Stride architectures each target a distinct bottleneck: the former reduces the spatial (sequence-length) axis from $N$ to $k$ tokens, while the latter expands effective channel (feature) capacity by parallelizing across $S$ VQC instances. Because these operations act on different dimensions of the token matrix $\mathbf{Z} \in \mathbb{R}^{N \times D}$, they can be applied in sequence within the same block; however, indirect interactions may arise through the shared VQC parameters and the attention-derived salience scores, so their joint effect need not be additive. The combined forward pass is:

\begin{enumerate}
    \item {Spatial compression:} The entropy-weighted attention salience scores $\{s_i\}_{i=1}^N$ are computed from the preceding MHA block (Section~\ref{subsec:filtering}). The top-$k$ patch indices are selected:
    \begin{equation}
        \tilde{\mathbf{Z}} = \mathbf{Z}_{\mathcal{I}_{salient}} \in \mathbb{R}^{k \times D}, \quad k < N
    \end{equation}
    The class token is always prepended to the selected set, guaranteeing that the global representation is preserved irrespective of the spatial pruning.
    \item {Channel parallelization:} The spatially compressed sequence $\tilde{\mathbf{Z}}$ is passed through the Q-Stride feed-forward block. Each of the $k$ surviving tokens is processed via $S$ parallel VQC instances according to the scheme in Section~\ref{subsec:qstride}, yielding output $\tilde{\mathbf{Z}}_{out} \in \mathbb{R}^{k \times D}$.
    \item {Residual integration:} A residual connection is applied over the filtered token set:
    \begin{equation}
        \mathbf{Z}^{(\ell)} = \tilde{\mathbf{Z}} + \mathrm{D}\!\left(\sigma\!\left(\tilde{\mathbf{Z}}_{out}\right)\right)
    \end{equation}
    and the compressed sequence $\mathbf{Z}^{(\ell)} \in \mathbb{R}^{k \times D}$ is propagated to the next transformer block.
\end{enumerate}

We hypothesize that the two modifications interact conditionally rather than additively, depending on dataset morphology. Spatial filtering should be beneficial when the image signal is spatially localized—so that discarded background patches carry negligible semantic content for the task. Channel parallelization, conversely, should benefit datasets where the variance in the feature embedding is distributed across many dimensions that cannot be captured by a narrow bottleneck. These two criteria are not necessarily satisfied simultaneously: a dataset with strongly localized features (e.g., DermaMNIST lesions) may profit from patch filtering while still being well-served by a low-stride bottleneck, if the classification decision boundary in that task is primarily spatial rather than channel-dimensional. By contrast, a structurally dense dataset (e.g., TissueMNIST textures) may see negligible benefit from patch pruning—and may even be harmed by it—while still responding favorably to higher strides.

Under this hypothesis, the combined approach would be the configuration most sensitive to dataset-specific properties, its joint effect depending on whether both the spatial and the channel bottleneck are active constraints for a given task. With three datasets that also differ in size, it is possible to check whether the results are consistent with this hypothesis, but not to test it properly.

\section{Experimental Setup}\label{sec:exp}

\subsection{Datasets}

All experiments were conducted using three biomedical imaging benchmarks within the MedMNIST v2~\citep{MedMNIST2023} collection, a standardized suite of MNIST-scale classification tasks spanning diverse clinical modalities. All datasets use a fixed 7:1:2 train--validation--test split and are evaluated on Area Under the Receiver Operating Characteristic Curve (AUC) and classification Accuracy (ACC).

DermaMNIST is a 7-class multi-class skin-lesion classification task derived from the HAM10000 dermoscopy dataset~\citep{MedMNIST2023}, comprising images of pigmented skin lesions across seven diagnostic categories: actinic keratoses, basal cell carcinoma, benign keratosis-like lesions, dermatofibroma, melanocytic nevi, melanoma, and vascular lesions. The dataset contains 10{,}015 total samples (7{,}007 training / 1{,}003 validation / 2{,}005 test), resized to $28{\times}28$ RGB pixels. The classification objective is to assign each dermoscopic image to its corresponding lesion category, a task complicated by high inter-class visual similarity and severe class imbalance, with melanocytic nevi constituting the dominant class. The MedMNIST v2 ResNet-18 baseline achieves an AUC of $0.917$ on the $28{\times}28$ test set. DermaMNIST serves as the primary development benchmark in this work owing to its centralized lesion morphology, where the diagnostic signal is spatially concentrated in the lesion body (a property expected to favor the attention-based patch filtering mechanism).

BreastMNIST is a binary classification task derived from a breast ultrasound dataset, where the objective is to distinguish malignant from non-malignant (normal and benign) breast masses. The dataset comprises 780 total samples (546 training / 78 validation / 156 test), resized to $28{\times}28$ pixels. Its small scale and the diffuse, boundary-defined nature of ultrasound masses---where the diagnostic signal is distributed across the full image rather than localized to a central region---are expected to make this dataset particularly sensitive to spatial compression. The MedMNIST v2 ResNet-18 baseline achieves an AUC of $0.901$ at $28{\times}28$ resolution. We therefore expected BreastMNIST to be the most challenging case for attention-based patch filtering, as its diffuse morphology does not conform to the centralized, background-separable structure that the filtering mechanism is designed to exploit.

TissueMNIST is an 8-class multi-class tissue texture classification task derived from human kidney cortex microscopy slides, where the objective is to discriminate between eight distinct cellular structural regions: collecting duct, distal convoluted tubule, glomerulus, interstitium, proximal convoluted tubule, proximal straight tubule, thick ascending limb, and Bowman's space. With 236{,}386 total samples (165{,}466 training / 23{,}640 validation / 47{,}280 test), it is the largest and most statistically powerful dataset in the evaluation. Images are $28{\times}28$ greyscale patches of uniformly stained tissue exhibiting periodic, globally distributed texture patterns rather than spatially localized structures. The MedMNIST v2 ResNet-18 baseline achieves an AUC of $0.930$ at $28{\times}28$ resolution. Owing to its homogeneous, high-frequency spatial structure, we expected TissueMNIST to be the most favorable testbed for Q-Stride channel parallelization, assuming that the classification-relevant variance is distributed uniformly across the feature embedding.

\begin{figure}[h!]
    \centering
    \includegraphics[width=0.98\linewidth]{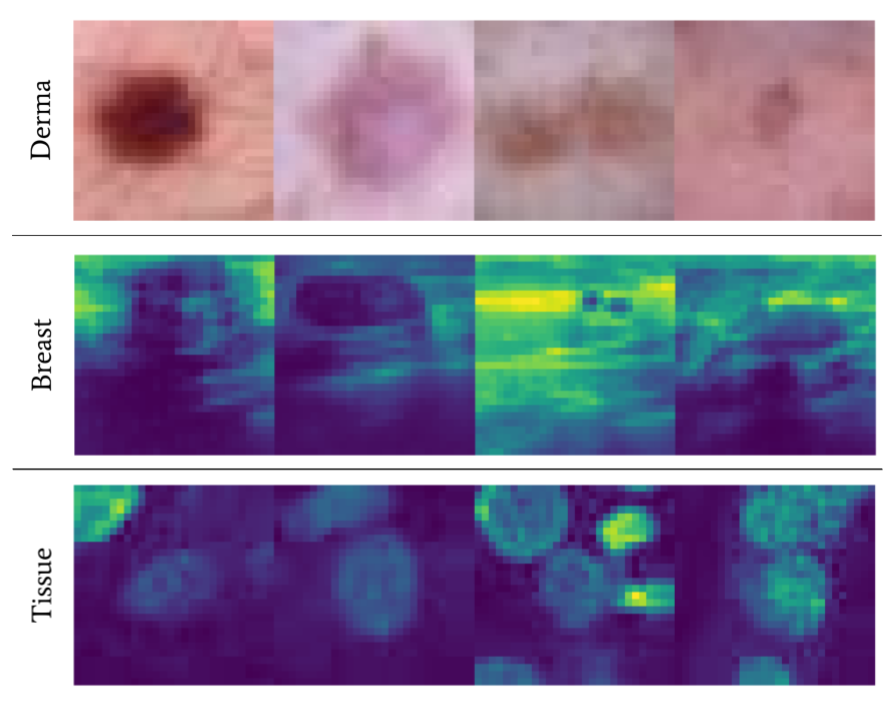}
    \caption{Representative samples from the three MedMNIST benchmarks. Row~1: DermaMNIST (centralized lesion). Row~2: BreastMNIST (diffuse ultrasound). Row~3: TissueMNIST (globally periodic texture).}
    \label{fig:datasets}
\end{figure}

Figure~\ref{fig:datasets} illustrates the qualitative visual distinctions between the three datasets. The DermaMNIST samples (Row 1) exhibit a characteristic centralized lesion structure (7-class, 10{,}015 samples): a well-delineated region of interest surrounded by comparatively uniform skin background whose redundancy can be exploited by attention-based patch filtering. The BreastMNIST samples (Row 2, binary, 780 samples), captured via ultrasound, display diffuse echogenicity patterns and indistinct mass boundaries spanning the majority of the image frame, with no clearly separable background region. The TissueMNIST samples (Row 3, 8-class, 236{,}386 samples) present periodic, globally structured textures in which the discriminating signal---the relative spatial arrangement of cellular sub-structures---is distributed uniformly across the entire $28{\times}28$ field. These morphological profiles motivate the hypotheses of Section~\ref{subsec:combined}, against which the results of Section~\ref{sec:results} are discussed: a spatial filtering strategy suited to centralized lesions need not generalize to diffuse or globally textured morphologies. The three datasets, however, also differ in size by more than two orders of magnitude, so that morphology and dataset size are confounded in this comparison.

\subsection{Training protocol}
All quantum circuits were implemented using PennyLane~\citep{Bergholm2018} and integrated into
PyTorch. Data were structured in a Patch-Major layout to optimize tensor access patterns during
sequence extraction. Models were trained with cross-entropy loss and the Adam optimizer~\citep{Kingma2015} for 100
epochs; the checkpoint achieving the lowest validation loss was selected, and test metrics were
computed from that checkpoint. All configurations were evaluated on Test AUC (ROC-AUC) and
Accuracy (ACC) across $n = 30$ independent experimental runs, with results reported as
mean~$\pm$~standard deviation.

Prior to the main comparative experiments, a preliminary {soft finetuning} phase was
conducted independently for each dataset. The objective was not to maximize absolute performance,
but to identify a lightweight ViT backbone configuration---in terms of embedding dimension $D$,
quantum bottleneck dimension $d$ (i.e., qubit count), patch size, and number of transformer
blocks $T$---whose {classical} (standard linear layer) feed-forward baseline achieves
reasonable performance on the respective task (Section~\ref{sec:res_baseline}) while remaining computationally tractable under
quantum circuit simulation. The resulting per-dataset configurations and their baseline trainable
parameter counts are summarized in Table~\ref{tab:parametercountbydataset}. All subsequent
experiments are conducted {exclusively} within these fixed backbone configurations; no
further architectural finetuning is performed across conditions.

Square patches were restricted to the divisors of the image side, so a grid search was carried out
over all admissible patch sizes $P \in \{1, 2, 4, 7, 14, 28\}$; $P=4$ was clearly the best option,
followed by $P=7$, while the remaining sizes performed markedly worse. Given the large number of
configurations evaluated in this study, small architectures were prioritized, and the embedding
dimension $D$ was kept small relative to the flattened patch dimension $d_{in}$, also because a
larger $D$ would result in a steeper dimensionality bottleneck $D \rightarrow d$ in the
feed-forward sub-layer. The number of transformer blocks was fixed at $T=2$, the smallest depth at
which attention-based filtering can affect the prediction: since the feed-forward sub-layer acts
token-wise and only the \texttt{[CLS]} token is used for classification, filtering in a single
block leaves the output unchanged, and its effect only propagates through the attention of
subsequent blocks. Regarding the bottleneck
dimension, values $d \in \{2, 3, \dots, 10\}$ were explored with the classical backbone on all
three datasets; all of them yielded very similar performance, with the embedding dimension $D$
playing a far more decisive role, so the final values of $d$ were chosen heuristically. Since the
aim of this work is to assess the feasibility of substituting linear layers with VQCs rather than
to maximize absolute performance, the specific value of $d$ is of secondary importance to the
comparison, provided that the substituted layers keep the same input--output dimensions and a
comparable number of parameters.

\begin{table}[h]
    \centering
    \caption{Dataset-specific ViT backbone hyperparameters, held fixed across all experiments. $d_{in}$: flattened patch dimension; $D$: embedding dimension; $d$: qubit count; $d_{out}$: output classes; $T$: transformer blocks; \#p: classical baseline parameter count. \vspace{5pt}}
    \begin{tabular}{ccccccc}
       \hline
       {Dataset} & $d_{in}$ & $D$ & $d$ & $d_{out}$ & $T$ & \#p \\[3pt] \hline
       DermaMNIST   & $48$ & $64$ & $4$ & $7$ & $2$ & $42{,}067$ \\
       BreastMNIST  & $16$ & $64$ & $3$ & $2$ & $2$ & $39{,}356$ \\
       TissueMNIST  & $16$ & $96$ & $6$ & $8$ & $2$ & $85{,}470$ \\
       \hline
    \end{tabular}
    \label{tab:parametercountbydataset}
\end{table}

\subsection{Architecture}
The comparative study then proceeds in four stages, each isolating or combining specific architectural modifications:

\begin{itemize}
    \item[(i)]~ {Baseline Hybrid ViT} ansatz search to select a
competitive VQC; 
    \item[(ii)]~{Attention-Based Patch Filtering} evaluated in isolation;
    \item[(iii)]~{Q-Stride Parallelization} evaluated in isolation; 
    \item[(iv)]~{Combined
Approach} applying both modifications simultaneously.
\end{itemize}

In each of the four stages, the quantum variants are compared against a classical counterpart
with the same architecture, described below. Such a matched classical control is essential, since
a classical bottleneck with the same parameter budget has been shown to match a hybrid quantum
Transformer, attributing its gain to architectural parsimony rather than to the quantum
layer~\citep{Chen2026}.

\subsubsection{Classical Model}

The classical reference model is the ViT backbone of Section~\ref{sec:methodology} in which the
VQC $\mathcal{Q}(\cdot\,;\boldsymbol{\theta})$ of each feed-forward sub-layer is replaced by a
standard trainable linear layer of the same input and output dimension $d$, so that the
feed-forward network uses a linear hidden layer. In stage~(i), this model, without patch filtering
and with $S=1$, is reported as ``Linear Layer'' in Table~\ref{tab:basevitvshybrid}. In
stages~(ii)--(iv), ``Classical'' denotes the architecture under study (patch filtering, Q-Stride,
or both) with the same linear-layer substitution; it therefore coincides with the ``Linear Layer''
model only in the configuration without filtering and with $S=1$. In addition, stage~(i) includes
a CNOT-only circuit, with no trainable parameters, as a quantum baseline.

\subsubsection{Baseline Hybrid ViT}

A central prerequisite for the subsequent structural experiments is identifying a VQC ansatz
that can genuinely compete with a standard, bottlenecked linear layer at equal
qubit-to-neuron dimensionality. This is non-trivial: the circuit must be expressive enough to match
the linear layer, yet shallow enough to keep its classical simulation tractable. To this end, a systematic ansatz search was performed
over the space of circuits with $u \in \{0, 1, 2\}$ trainable single-qubit rotation layers (U3)
and $e \in \{0, 1, 2\}$ two-qubit entangling layers (CRX), strictly alternating between the two
types, that is, a layer of U3 rotations is always followed by a layer of CRX gates and vice
versa. Each configuration was evaluated in two entanglement regimes: a {fixed-parameter}
regime in which the CRX rotation angles are held constant at $\phi = \pi/3$ (denoted
CRX$_{\pi/3}$), and a {fully-trainable} regime in which the angles are treated as free
parameters $\boldsymbol{\theta}$ optimized by gradient descent (denoted CRX$_{\theta}$). Two
ablation baselines were also included: a classical linear layer (replacing the VQC
entirely) and a purely entangling circuit with zero rotation layers (CNOT, no trainable
parameters).

The search thus spans the following circuit families:
\begin{equation}
\begin{aligned}
    \mathcal{A} = \bigl\{\,&u\cdot\mathrm{U3} + e\cdot\mathrm{CRX}_{\pi/3} \;\big|\; u,e \in \{0,1,2\}\bigr\} \\
    &\cup \\
    \bigl\{\,&u\cdot\mathrm{U3} + e\cdot\mathrm{CRX}_{\theta} \;\big|\; u \in \{0,1,2\},\; e \in \{1,2\}\bigr\}.
\end{aligned}
\end{equation}
All configurations were evaluated under the baseline condition (no patch filtering, stride $S=1$), i.e., with no patch filtering and no channel parallelization. The two
highest-scoring ansätze in this search (Section~\ref{sec:res_baseline})---$2\cdot\mathrm{U3} + 1\cdot\mathrm{CRX}_{\pi/3}$
(hereafter ``Quantum'') and $2\cdot\mathrm{U3} + 1\cdot\mathrm{CRX}_{\theta}$ (hereafter
``QuantumT$_q$'')---are carried forward as the quantum representatives in all subsequent
structural experiments.

\subsubsection{Attention-Based Patch Filtering}

To evaluate the effect of spatial token reduction in isolation, experiments were conducted under
two attention regimes at a fixed stride $S=1$: Base (all $N$ tokens forwarded to the feed-forward
block); and Filter (only the top-$k$ salient tokens, selected via
entropy-weighted attention scores). Three feed-forward variants
were tested in each regime: Classical (standard linear layer), Quantum
($2\cdot\mathrm{U3} + 1\cdot\mathrm{CRX}_{\pi/3}$), and QuantumT$_q$
($2\cdot\mathrm{U3} + 1\cdot\mathrm{CRX}_{\theta}$), yielding a $2 \times 3$ factorial design
per dataset. Holding the stride fixed ensures that any observed performance change is attributable
solely to the spatial compression introduced by attention-based filtering.

\subsubsection{Q-Stride Parallelization}

To evaluate channel-wise parallelization in isolation, the Q-Stride factor
$S \in \{1, 2, 4, 8\}$ was varied across the three architecture variants while holding the
attention regime fixed (no patch filtering; all $N$ patches processed). When $S = 1$, no channel slicing was applied:
the entire $d$-dimensional bottleneck vector was processed by a single VQC (or linear layer),
recovering the baseline configuration exactly. For $S > 1$, the embedding is first projected
from $D$ to $S \cdot d$ dimensions via $\mathbf{W}_1$, partitioned into $S$ non-overlapping
slices of width $d$, processed independently and in parallel by $S$ VQC instances sharing
parameters, and the outputs are concatenated before $\mathbf{W}_2$. The resulting $4 \times 3$
factorial design per dataset was evaluated over $n = 30$ independent runs.

\subsubsection{Combined Approach: Attention Filtering and Q-Stride Parallelization}

The final experimental condition evaluates the simultaneous application of both
modifications: spatial token reduction (attention filtering active) and channel-wise parallelization
($S \in \{1, 2, 4, 8\}$). This $4 \times 3$ factorial design mirrors the Q-Stride experiment
but with the sequence permanently compressed to the top-$k$ salient patches prior to the
feed-forward block. The primary purpose is to determine whether the two modifications interact
additively, synergistically, or destructively. Although the two modifications target different
dimensions of the token matrix (sequence length $N$ for filtering and channel width $D$ for
Q-Stride) indirect interactions may arise through the shared VQC parameters and the
attention-derived salience scores, so their joint effect is treated as an open empirical
question rather than a predictable outcome. Dataset morphology is expected to play a
moderating role, consistent with the conditional analysis established in
Section~\ref{subsec:combined}. Each of the resulting twelve conditions per dataset is
evaluated over $n = 30$ independent runs.

\subsection{Computational Complexity \& Scaling}\label{sec:scaling}

Evaluating the true viability of hybrid models requires a holistic view that balances theoretical parameter reduction against the actual computational bandwidth (floating-point operations, FLOPs) required during the forward pass. 

\subsubsection{Parameter count}
To quantify parameter efficiency against computational cost, we define the total parameter count $P_{total}$. With $D$ and $d$ being the attention embedding dimension and MLP hidden layer dimension respectively, $Q \in \{0, 1\}$ denoting the VQC layer, $S$ the stride and $Q_t \in \{0, 1\}$ denoting trainable entanglement:

\begin{equation}\begin{aligned} \label{parameters}
P_{total} &= D(d_{in} + N + 4 + d_{out}) + d_{out}^2 + 4d_{out} \: + \\[6pt]
&\quad \:\: + \:T \:\bigg[ \: 4D^2 + 2SdD + 9D +Sd + 2d + 3 \\
&\quad \:\: + \:Q(6 + Q_t)d + (1 - Q)(d^2 + d) \: \bigg] 
\end{aligned}\end{equation}

Table \ref{tab:parametercountbydataset} delineates the total trainable parameter footprint of the purely classical baseline architectures across the three evaluated datasets. The substitution itself replaces the $d^2 + d$ parameters of the linear layer by the $(6 + Q_t)d$ parameters of the VQC (as shown in Eq.~(\ref{parameters}), so the VQC has at least as many parameters as the linear layer for $d \le 5 + Q_t$ and fewer only beyond. In either case, this term is small compared with the classical projections $\mathbf{W}_1$ and $\mathbf{W}_2$ ($2SdD$ parameters per block) and the attention weights ($4D^2$ per block): since $d < D$, the $\mathcal{O}(d^2) \rightarrow \mathcal{O}(d)$ reduction of the replaced layer remains dominated by the $\mathcal{O}(Dd)$ projections at any scale, and the substitution does not materially change the total parameter count.

\subsubsection{Computational Complexity and FLOPs}

We now establish the analytical computational complexity for our architecture. It is critical to distinguish between the classical FLOPs required to simulate the Quantum Variational Circuit (QVC) during the prototyping phase, and the theoretical operational cost of native execution on a QPU.

Let $N$ be the initial sequence length, $M$ the reduced sequence length surviving the attention-based filtering step ($M \le N$), and $\mathcal{F}_{fw}$ the total operation count of the feedforward module after the MHSA. The total classical FLOP footprint $\mathcal{F}$ of the surrounding Transformer backbone is derived as:

\begin{equation}\label{eq:total_flops}
\begin{aligned}
\mathcal{F} = \;& 2Nd_{in}D + 4N^2D + 8ND^2 \\
&+ (T-1)(4M^2D + 8MD^2) \\
&+ T\cdot \mathcal{F}_{fw} + 2Dd_{out}
\end{aligned}
\end{equation}\vspace{7pt}

\noindent where the feedforward complexity $\mathcal{F}_{fw}$ depends entirely on the chosen execution backend:

\begin{equation}\label{FLOPs}
\mathcal{F}_{fw} =
    \begin{cases}
        S M \cdot (4Dd + G \cdot 2^{d+1})\:\:, {fw}= \text{QVC}_{(Sim)} \\
        S M \cdot (4Dd + \mathcal{O}(G \cdot \mathcal{S}))\:, {fw}= \text{QVC}_{(QPU)} \\
        S M \cdot (4Dd + 2d^2) \quad \:\:\:\:\:\:,{fw} = \text{MLP}
    \end{cases}
\end{equation}
\vspace{3pt}

Eq.~(\ref{FLOPs}) highlights a fundamental computational dichotomy. Under a classical simulation regime, the calculation of the state vector scales linearly with the stride dimension $S$ but exponentially with the qubit count $d$, underscoring the need to keep the qubit count of each circuit small, which Q-Stride does while widening the bottleneck at a cost linear in $S$. 

However, when deployed on native quantum hardware, the exponential matrix multiplication penalty vanishes. The quantum operations are executed as physical state evolutions, meaning complexity is bounded by the number of quantum gates $G$ and the number of measurement shots $\mathcal{S}$ required to accurately estimate the expectation values. Consequently, the Q-Stride modification acts not only as a simulation heuristic, but as a robust hardware-aware design; by keeping the spatial qubit requirement ($d$) and circuit depth ($G$) low per stride, it directly mitigates the decoherence and gate error rates prevalent in current NISQ devices.

\subsubsection{Analytical Inference Runtime}\label{sec:runtime}

Wall-clock measurements on shared, multi-tenant servers are dominated by load-dependent variance and, for the hybrid models, by the classical state-vector simulation of the circuits, which says nothing about native execution. We therefore estimate analytically the time needed to run one forward pass over every image of each dataset (training, validation and test splits combined: $780$, $10{,}015$ and $236{,}386$ images for BreastMNIST, DermaMNIST and TissueMNIST, respectively), assuming working quantum hardware with $n_{\mathrm{shots}} = 1024$ shots per circuit evaluation. The estimate combines the operation count of Eq.~(\ref{eq:total_flops}) with the structure of the circuit, and rests on the following representative hardware parameters, which are assumed rather than measured:
\begin{itemize}
    \item {Central Processing Unit (CPU), as sequential host:} a single core of an academic workstation or server processor (Intel Xeon Silver or AMD EPYC class) with a sustained FP32 throughput of $R_{\mathrm{CPU}} = 75$~GFLOPS, within a $50$--$100$~GFLOPS range, so that tokens and stride slices are processed one after another.
    \item {Graphics Processing Unit (GPU), as parallel host:} an academic research GPU (NVIDIA RTX~3090, RTX~A5000 or A100 PCIe class) with an effective FP32 throughput of $R_{\mathrm{GPU}} = 25$~TFLOPS, within a $20$--$30$~TFLOPS range, parallelizing over tokens, patches and batch.
    \item {QPU:} a superconducting processor of the IBM Eagle/Heron class, with a single-qubit gate time $t_{1q} = 35$~ns, a two-qubit gate time $t_{2q} = 300$~ns (CRX or CNOT) and a readout plus active-reset time $t_{\mathrm{meas}} = 1.5~\mu$s per shot.
\end{itemize}

A circuit evaluation consists of the $R_Y$ encoding layer, the two U3 layers, the cyclic ring of $d$ CRX gates (which share qubits and are therefore executed one after another), and the simultaneous readout of all qubits, so that the $n_{\mathrm{shots}}$ shots yield all $d$ expectation values $\langle Z_i\rangle$ at once. Treating the CRX as a native gate, one shot lasts $t_{\mathrm{shot}} = 3\,t_{1q} + d\,t_{2q} + t_{\mathrm{meas}}$ and one circuit evaluation $t_{\mathrm{circ}} = n_{\mathrm{shots}}\,t_{\mathrm{shot}}$, which gives $2.57$, $2.87$ and $3.49$~ms for the $d = 3, 4, 6$ qubits of BreastMNIST, DermaMNIST and TissueMNIST (Table~\ref{tab:parametercountbydataset}); the Quantum and QuantumT$_q$ ans\"atze have the same depth and hence the same time. The sequence has $N = 50$ tokens (49 patches and the \texttt{[CLS]} token), reduced to $M = 25$ by the attention filter ($k = 24$ patches plus \texttt{[CLS]}), and each of the $T = 2$ blocks applies the feed-forward network to all $M$ tokens. Two regimes are considered. In the \emph{sequential} regime, the host (CPU) executes all classical operations and a single $d$-qubit register evaluates the $M$ token circuits and $S$ stride slices of every block one after another, i.e., $T M S$ circuit evaluations per image. In the \emph{parallel} regime, the host (GPU) executes the classical operations in parallel and the QPU provides $M S d$ independent qubit registers, so that the $M S$ circuits of a block run simultaneously in a single circuit time and only the $T$ blocks remain sequential. In both regimes images are processed one at a time, and the time per image is
\begin{equation}\label{eq:runtime}
\begin{aligned}
t_{\mathrm{seq}} &= \frac{\mathcal{F}_{\mathrm{host}}}{R_{\mathrm{CPU}}} + T\,M\,S\,t_{\mathrm{circ}},\\
t_{\mathrm{par}} &= \frac{\mathcal{F}_{\mathrm{host}}}{R_{\mathrm{GPU}}} + T\,t_{\mathrm{circ}},
\end{aligned}
\end{equation}
where $\mathcal{F}_{\mathrm{host}}$ is Eq.~(\ref{eq:total_flops}) evaluated with the QPU branch of Eq.~(\ref{FLOPs}), in which only the classical projections $4SMDd$ remain on the host, and the classical baseline ($S = 1$, $M = N$) uses the MLP branch.

Table~\ref{tab:runtime} lists the whole-dataset totals obtained from Eq.~(\ref{eq:runtime}). The runtime is dominated by quantum execution: the host needs only $3.4$--$11.3$~MFLOP per image, so the classical baseline processes the whole of TissueMNIST in $30.5$~s on one CPU core ($22.9$--$45.8$~s over the assumed range) or in $92$~ms on the GPU, whereas $1024$ shots per circuit raise the hybrid models to $22.9$~h (sequential) or $27.5$~min (parallel) for the same dataset, with the classical host contributing less than $0.01\%$ of the time. Attention filtering halves the number of circuit evaluations per image ($TNS = 100$ to $TMS = 50$ at $S = 1$) and therefore exactly halves the sequential time ($22.9$~h to $11.5$~h on TissueMNIST), whereas it lowers the host operation count by only $27$--$28\%$; in the parallel regime it leaves the time unchanged and only halves the register width. Q-Stride multiplies the sequential time by $S$ ($22.9$~h at $S = 1$ to $183$~h at $S = 8$ on TissueMNIST), whereas the parallel time remains at $27.5$~min for all strides, since additional slices occupy additional registers rather than additional time; consequently, the Combined Approach at stride $S$ has the same sequential time as Q-Stride at stride $S/2$. This is the hardware-level counterpart of the argument of Eq.~(\ref{FLOPs}): raising $S$ enlarges the channel capacity at no cost in time provided that $S$ registers are available, since even with sequential tokens the time is then $T M\,t_{\mathrm{circ}}$, equal to the $S = 1$ sequential value. Totals scale linearly with the number of images: TissueMNIST has $303$ times more images than BreastMNIST and, owing to its longer circuit ($d = 6$ versus $3$), requires about $410$ times more time.

\begin{table*}[]
    \centering
    \caption{Estimated whole-dataset forward-pass time (training + validation + test images) for $n_{\mathrm{shots}} = 1024$, $T = 2$ blocks and $N = 50$ tokens ($M = 25$ with attention filtering). Seq.: CPU at $75$~GFLOPS and a single $d$-qubit register ($T M S$ circuit evaluations per image, listed in the second column). Par.: GPU at $25$~TFLOPS and $M S d$ qubit registers ($T$ sequential circuit evaluations per image). Quantum ($S{=}1$) coincides with Q-Stride at $S{=}1$, Filter ($S{=}1$) with the Combined Approach at $S{=}1$, and the Quantum and QuantumT$_q$ ans\"atze have identical times.}
    \label{tab:runtime}
    \begin{tabular}{lccccccc}
    \toprule
    & & \multicolumn{2}{c}{Breast ($780$)} & \multicolumn{2}{c}{Derma ($10{,}015$)} & \multicolumn{2}{c}{Tissue ($236{,}386$)} \\
    \cmidrule(lr){3-4} \cmidrule(lr){5-6} \cmidrule(lr){7-8}
    \textbf{Configuration} & Circ./img & Seq. & Par. & Seq. & Par. & Seq. & Par. \\
    \midrule
    Classical & 0 & 49.3\,ms & 148\,$\mu$s & 664\,ms & 1.99\,ms & 30.5\,s & 91.6\,ms \\
    \midrule
    Quantum ($S{=}1$) & 100 & 3.34\,min & 4.00\,s & 48.0\,min & 57.5\,s & 22.9\,h & 27.5\,min \\
    Filter ($S{=}1$) & 50 & 1.67\,min & 4.00\,s & 24.0\,min & 57.5\,s & 11.5\,h & 27.5\,min \\
    \midrule
    Q-Stride $S{=}2$ & 200 & 6.67\,min & 4.00\,s & 1.60\,h & 57.5\,s & 45.8\,h & 27.5\,min \\
    Q-Stride $S{=}4$ & 400 & 13.3\,min & 4.00\,s & 3.20\,h & 57.5\,s & 91.6\,h & 27.5\,min \\
    Q-Stride $S{=}8$ & 800 & 26.7\,min & 4.00\,s & 6.39\,h & 57.5\,s & 183\,h & 27.5\,min \\
    \midrule
    Combined $S{=}2$ & 100 & 3.34\,min & 4.00\,s & 48.0\,min & 57.5\,s & 22.9\,h & 27.5\,min \\
    Combined $S{=}4$ & 200 & 6.67\,min & 4.00\,s & 1.60\,h & 57.5\,s & 45.8\,h & 27.5\,min \\
    Combined $S{=}8$ & 400 & 13.3\,min & 4.00\,s & 3.20\,h & 57.5\,s & 91.6\,h & 27.5\,min \\
    \bottomrule
    \end{tabular}
    \vspace{15pt}
\end{table*}

These figures are idealized lower bounds. The fully parallel regime requires $M S d$ qubits, i.e., $1{,}200$, $1{,}600$ and $2{,}400$ qubits at $S = 8$ and $M = 50$ for the three datasets, far beyond the registers of current devices, and all estimates neglect the kernel-launch latency and memory-bandwidth limits of the GPU, host--QPU communication, compilation, queueing, and the routing overhead of mapping the CRX ring onto a limited qubit connectivity. A repetition rate of $5$--$10~\mu$s per shot, which would also account for reset and control overheads, would lengthen every QPU time by a factor of $1.5$--$4$ without altering these trends. Training, which requires additional circuit evaluations for every gradient, is outside the scope of this estimate.

\section{Results and Discussion}\label{sec:results}

All results are reported as mean~$\pm$~standard deviation over $n = 30$ independent experimental runs.
Since the baseline configuration was re-run independently for each experiment, results for nominally identical configurations may differ slightly across tables owing to run-to-run variance.
Across Tables~\ref{tab:basevitvshybrid}--\ref{tab:stride_regression}, datasets are abbreviated as follows: Derma refers to DermaMNIST (7-class dermoscopy), Breast to BreastMNIST (binary ultrasound), and Tissue to TissueMNIST (8-class kidney cortex microscopy).
The three feed-forward architectures compared are: Classical (standard linear layer), Quantum ($2{\cdot}\mathrm{U3} + 1{\cdot}\mathrm{CRX}_{\pi/3}$, fixed entangling weights), and QuantumT$_q$ ($2{\cdot}\mathrm{U3} + 1{\cdot}\mathrm{CRX}_{\theta}$, fully trainable entangling weights).
Differences between two configurations were assessed with two-sided Welch's $t$-tests computed from the reported means and standard deviations ($n = 30$ runs each). In Tables~\ref{tab:basevitvshybrid}--\ref{tab:auc_filterstride}, $^{\downarrow}$ identifies a quantum configuration whose mean AUC is significantly lower than that of the classical reference within the same group (the Linear Layer in Table~\ref{tab:basevitvshybrid} and the Classical variant otherwise) after Holm--Bonferroni correction within each table ($\alpha = 0.05$); no quantum configuration is significantly above its classical reference.

\subsection{Baseline Hybrid ViT}\label{sec:res_baseline}
Table~\ref{tab:basevitvshybrid} shows that, at equal bottleneck width, a VQC can replace the linear layer without measurable loss, but also that the circuit adds little to the classical projections that surround it. On DermaMNIST, all sixteen circuits lie within $0.23$ AUC points of each other and none differs significantly from the linear layer, including the four circuits without trainable parameters (CNOT and $0\cdot$U3 + $e\cdot$CRX$_{\pi/3}$). On BreastMNIST, fifteen of the sixteen circuits have a higher mean AUC than the linear layer (differences from $-0.57$ to $+1.87$ points), but none of these differences survives the correction for multiple comparisons, and the ranking of the ans\"atze is not reproducible: the $2\cdot$U3 + $1\cdot$CRX$_{\pi/3}$ circuit, which reaches the highest mean ($81.02 \pm 2.55\%$), scored $78.80 \pm 1.94\%$ when re-run for the filtering experiment (Table~\ref{tab:placeholder}). Only TissueMNIST, whose small run-to-run dispersion makes differences of a few hundredths of a point detectable, separates the circuits: all circuits with at most one rotation layer lie below the linear layer, by $0.05$--$0.44$ points, significantly so for all but the rotation-only $1\cdot$U3 + $0\cdot$CRX$_{\pi/3}$ circuit, whereas none of the circuits with two rotation layers differs significantly from it.

Across all three datasets, adding entangling layers never improves significantly on the rotation-only circuit with the same number of rotation layers ($p > 0.12$), and on TissueMNIST it lowers the AUC significantly in four of the twelve cases (uncorrected $p < 0.02$). The differences between circuits are therefore due to the trainable single-qubit rotations rather than to the entangling gates, and since even the circuits without trainable parameters come within $0.23$ and $0.46$ points of the best circuit on DermaMNIST and TissueMNIST, respectively, the classical projections $\mathbf{W}_1$ and $\mathbf{W}_2$ appear to carry most of the learning. In absolute terms, the hybrid and classical models match the MedMNIST ResNet-18 benchmark on DermaMNIST ($91.9$ vs.\ $91.7$) but remain about $3$ points below it on TissueMNIST ($90.3$ vs.\ $93.0$) and about $10$ points below it on BreastMNIST ($79$--$81$ vs.\ $90.1$), reflecting the deliberately small backbones of Table~\ref{tab:parametercountbydataset}. Since no ansatz is significantly better than the others, the two with the highest mean AUC on at least one dataset, which also cover the fixed and trainable entanglement regimes, are carried forward to the subsequent experiments: ``Quantum'' ($2\cdot$U3 + $1\cdot$CRX$_{\pi/3}$) and ``QuantumT$_q$'' ($2\cdot$U3 + $1\cdot$CRX$_{\theta}$).
\begin{table*}[]
    \centering
    \caption{Mean $\pm$ std (30 runs) test AUC (\%) for all evaluated VQC ans\"atze. The top two rows are both the non-quantum and quantum baselines (linear layer; CNOT-only). Remaining rows sweep U3$\times$CRX combinations under fixed ($\mathrm{CRX}_{\pi/3}$) or trainable ($\mathrm{CRX}_{\theta}$) entangling gates. Horizontal rules separate U3-layer groups. $^{\downarrow}$: significantly below the Linear Layer (Welch's $t$-test, Holm--Bonferroni-corrected within the table, $\alpha = 0.05$). \vspace{17pt}}
    \begin{tabular}{lccc}
\hline
{Circuit} & {Derma} & {Breast} & {Tissue}\\
\hline
 Linear Layer                       & $91.84 \pm 0.27$              & $79.15\pm 2.59$   & $90.28 \pm 0.08$\\
 CNOT                               & $91.69 \pm 0.31$              & $80.42 \pm 2.33$  & $89.84\pm 0.12^{\downarrow}$\\
 \hline
 $0\cdot$U3 + $0\cdot$CRX$_{\pi/3}$ & $91.81 \pm 0.23$              & $79.30 \pm 2.30$  & $90.17\pm0.09^{\downarrow}$\\
 $0\cdot$U3 + $1\cdot$CRX$_{\pi/3}$ & $91.76 \pm 0.29$              & $80.09 \pm 1.91$  & $90.12\pm0.03^{\downarrow}$\\
 $0\cdot$U3 + $2\cdot$CRX$_{\pi/3}$ & $91.74 \pm 0.23$              & $78.58 \pm 2.49$  & $90.05\pm0.08^{\downarrow}$\\
\hline
 $1\cdot$U3 + $0\cdot$ CRX$_{\pi/3}$& $91.84 \pm 0.25$              & $79.91 \pm 2.12$  & $90.23 \pm 0.10$\\
 $1\cdot$U3 + $1\cdot$CRX$_{\pi/3}$ & $91.86 \pm 0.27$              & $80.52 \pm 2.38$  & $90.19 \pm 0.09^{\downarrow}$\\
 $1\cdot$U3 + $2\cdot$CRX$_{\pi/3}$ & $91.80 \pm 0.25$              & $79.97 \pm 2.35$  & $90.17 \pm 0.08^{\downarrow}$\\
\hline
 $2\cdot$U3 + $0$ CRX$_{\pi/3}$     & $91.88 \pm 0.22$              & $80.26 \pm 2.76$  & $90.27\pm 0.09$\\
 $2\cdot$U3 + $1\cdot$CRX$_{\pi/3}$ & $91.86 \pm 0.27$              & $81.02 \pm 2.55$  & $90.26\pm 0.11$\\
 $2\cdot$U3 + $2\cdot$CRX$_{\pi/3}$ & $91.81 \pm 0.24$              & $79.93 \pm 1.93$  & $90.22\pm 0.12$\\
 \hline
 $0\cdot$U3 + $1$ CRX$_{\theta}$    & $91.83 \pm 0.26$              & $79.66 \pm 1.95$  & $90.15\pm0.08^{\downarrow}$\\
 $0\cdot$U3 + $2$ CRX$_{\theta}$    & $91.90 \pm 0.22$              & $79.58 \pm 2.49$  & $90.11\pm0.06 ^{\downarrow}$\\
 \hline
 $1\cdot$U3 + $1$ CRX$_{\theta}$    & $91.84 \pm 0.26$              & $80.35 \pm 2.17$  & $90.21\pm 0.06^{\downarrow}$\\
 $1\cdot$U3 + $2$ CRX$_{\theta}$    & $91.89 \pm 0.27$              & $80.11 \pm 2.97$  & $90.20\pm0.07^{\downarrow}$\\
 \hline
 $2\cdot$U3 + $1$ CRX$_{\theta}$    & $91.92 \pm 0.20$ & $80.58 \pm 2.17$  & $90.30\pm 0.08$\\
 $2\cdot$U3 + $2$ CRX$_{\theta}$    & $91.88 \pm 0.25$              & $80.33 \pm 2.55$  & $90.23\pm 0.09$\\
\hline
\end{tabular}
    \label{tab:basevitvshybrid}
\end{table*}

\subsection{Attention-based Patch Filtering}\label{sec:res_filter}
Halving the sequence length lowers the classical operation count of Eq.~(\ref{eq:total_flops}) by $27$--$28\%$ and halves the number of circuit evaluations per image (Section~\ref{sec:runtime}, Table~\ref{tab:runtime}). Its effect on the AUC depends on the dataset (Table~\ref{tab:placeholder}). On TissueMNIST, filtering lowers the AUC of all three variants by $0.26$--$0.31$ points ($p < 0.001$), a small but consistent loss that persists at every stride (as it will be shown in Section~\ref{sec:res_combined}, Table~\ref{tab:auc_filterstride}). On DermaMNIST ($0.00$ to $+0.12$ points, $p \geq 0.069$) and BreastMNIST ($-0.13$ to $+0.96$ points, $p \geq 0.22$), the changes are not significant, so filtering halves the number of tokens at no measurable cost on these two datasets. The classical and quantum variants respond alike, and no quantum variant differs significantly from the Classical one under either condition, so the effect reflects the classical attention mechanism rather than the quantum layer. This pattern is consistent with the morphological hypothesis of Section~\ref{subsec:combined}, since the diagnostic signal of DermaMNIST is concentrated in the lesion, whereas the textures of TissueMNIST span the whole image. However, the small gain on DermaMNIST is not significant and cannot be taken as evidence of a region-of-interest effect, and BreastMNIST, which we expected to be the most sensitive to filtering, shows no measurable loss.

\subsection{Q-Stride Architecture}\label{sec:res_qstride}
On DermaMNIST and BreastMNIST, the AUC shows no significant trend with the stride for any of the three variants (Table~\ref{tab:auc_stride}, Section~\ref{sec:stride_regression}). The only significant difference between variants on these datasets, QuantumT$_q$ below Classical on BreastMNIST at $S = 4$, coincides with the highest Classical mean on that dataset ($80.93\%$) and does not recur at other strides. 

On TissueMNIST, the AUC increases with the stride for all three variants, from $90.26$--$90.30\%$ at $S = 1$ to $90.39$--$90.47\%$ at $S = 8$ (statistically significant for all three, as it will be detailed in Section~\ref{sec:stride_regression}). The Classical variant gains at least as much as the quantum ones: its slope is the largest of the three ($+0.063$ against $+0.044$ and $+0.035$ percentage points per doubling of $S$), and at $S = 8$ it is significantly above the Quantum variant. The improvement therefore stems from the classical projections, which widen from $D \times d$ to $D \times Sd$ (Section~\ref{subsec:qstride}), rather than from the quantum layer: Q-Stride adds classical bottleneck capacity while keeping each circuit at $d$ qubits, but the results give no indication that it unlocks a quantum contribution. The gains are also modest in absolute terms ($0.10$--$0.19$ points from $S = 1$ to $S = 8$) and should be interpreted as a directional signal rather than a definitive demonstration at larger scale.

\subsection{Combined Approach}\label{sec:res_combined}
The Combined Approach (Table~\ref{tab:auc_filterstride}) behaves approximately as the sum of its two components. On TissueMNIST, its AUC lies $0.24$--$0.35$ points below the corresponding Q-Stride value at every stride and for every variant ($p < 0.001$), close to the filtering cost at $S = 1$, while the upward trend with the stride is preserved. On DermaMNIST, it matches or slightly exceeds the Q-Stride results ($0.00$ to $+0.16$ points), and on BreastMNIST the differences ($-1.62$ to $+1.18$ points) remain within the run-to-run dispersion of that dataset. We therefore found no evidence of the conditional, non-additive interaction hypothesized in Section~\ref{subsec:combined}. As in the previous experiments, the classical and quantum variants behave alike: the only significant difference between them, on TissueMNIST at $S = 2$, amounts to $0.08$ points.

\subsection{Statistical Analysis of Q-Stride Scaling}\label{sec:stride_regression}
\begin{figure*}[h]
    \centering
    \includegraphics[width=0.85\textwidth]{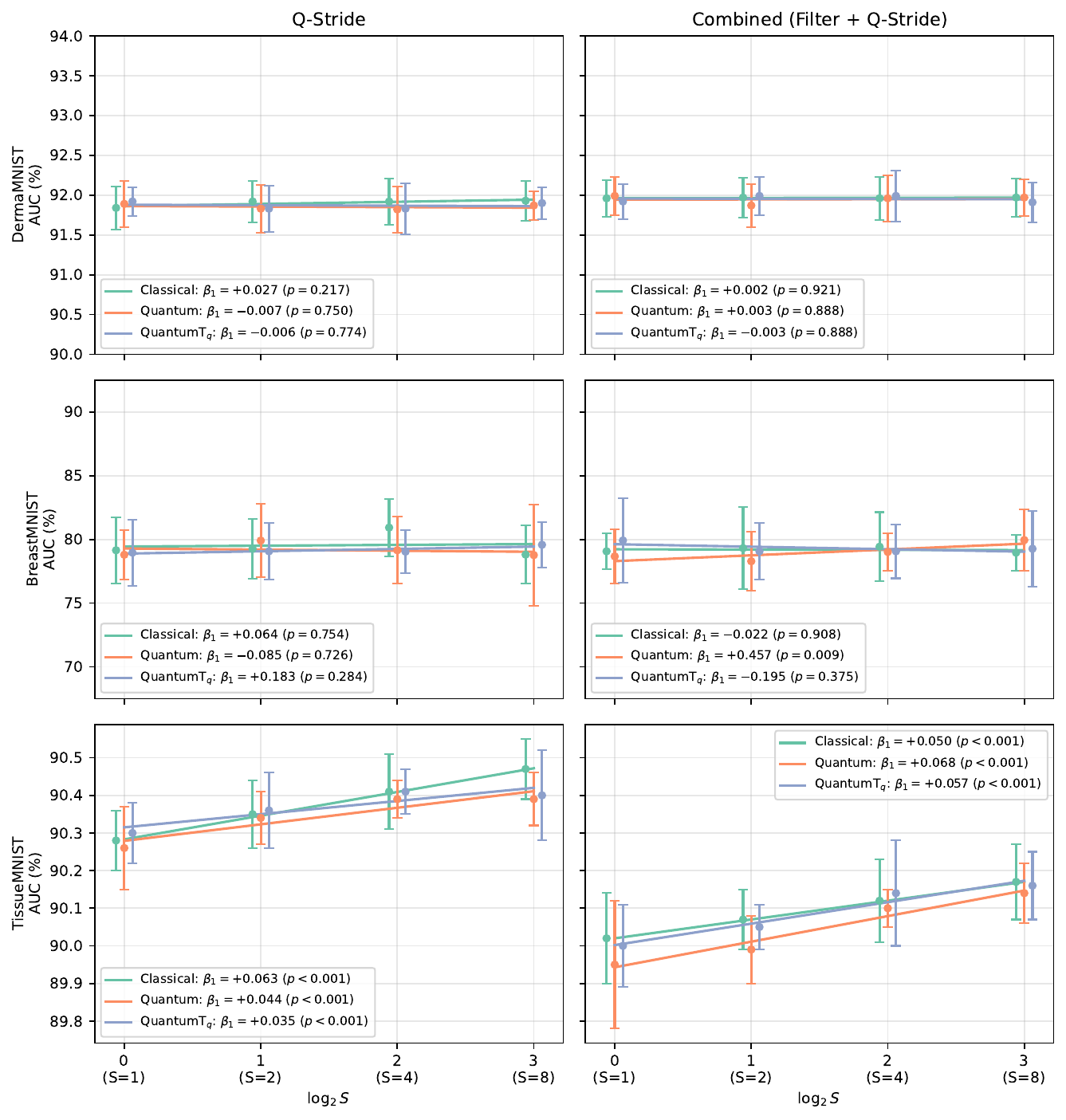}
    \caption{Test AUC (\%) versus $\log_2 S$ for the Q-Stride (left) and Combined Approach (right) experiments on DermaMNIST, BreastMNIST and TissueMNIST (top to bottom). Markers show the mean~$\pm$~standard deviation of the $30$ runs per stride, horizontally offset for readability; lines show the least-squares fits of Eq.~(\ref{eq:stride_regression}), with the slope $\beta_1$ and its $p$-value given in the legend. Vertical axes are scaled per dataset. Coefficients are listed in Table~\ref{tab:stride_regression}.}
    \label{fig:stride_regression}
\end{figure*}

To determine whether the stride-dependent trends in Tables~\ref{tab:auc_stride} and~\ref{tab:auc_filterstride} exceed run-to-run variability, an ordinary least-squares regression
\begin{equation}\label{eq:stride_regression}
    y = \beta_0 + \beta_1 \log_2 S + \varepsilon
\end{equation}
was fitted to the test AUC $y$ separately for each dataset, feed-forward variant and experiment (Q-Stride and Combined Approach), with $\log_2 S \in \{0, 1, 2, 3\}$ and $30$ observations per stride ($n = 120$ per fit). The slope $\beta_1$ thus measures the change in the metric, in percentage points, per doubling of $S$, and the null hypothesis $H_0\colon \beta_1 = 0$ is evaluated with a two-sided $t$-test on $n - 2 = 118$ degrees of freedom at $\alpha = 0.05$. Because the stride is constant within each group of $30$ runs, the least-squares estimates, their standard errors and $R^2$ depend on the individual runs only through the mean and standard deviation of each group; they were therefore computed exactly from the values reported in Tables~\ref{tab:auc_stride} and~\ref{tab:auc_filterstride}, taking the reported standard deviations as sample standard deviations, without requiring the per-run values, which were not retained. The fitted coefficients are listed in Table~\ref{tab:stride_regression}, and the fits are shown in Figure~\ref{fig:stride_regression}.

On TissueMNIST, the AUC slope is positive and significant for all three feed-forward variants in both experiments ($\beta_1$ between $+0.035$ and $+0.068$ percentage points per doubling of $S$, $t_{118} \geq 4.57$, $p < 0.001$), with the stride accounting for $15$--$40\%$ of the variance ($R^2 = 0.150$--$0.399$). The Classical variant shares this trend: its slope is the largest of the three in the Q-Stride experiment ($+0.063$) and lies within the range of the quantum variants in the Combined Approach ($+0.050$). Accuracy shows a similar pattern, with five of the six TissueMNIST slopes significant against one of the twelve slopes on the other two datasets, but only the AUC fits are tabulated. In contrast, none of the AUC slopes on DermaMNIST is significant ($|t_{118}| \leq 1.24$, $p \geq 0.217$, $R^2 \leq 0.013$), and on BreastMNIST the only significant fit is the Quantum variant under the Combined Approach ($\beta_1 = +0.457$, $t_{118} = 2.64$, $p = 0.009$). This isolated result should be interpreted with caution: the underlying stride means are non-monotonic (Table~\ref{tab:auc_filterstride}), the Classical and QuantumT$_q$ variants in the same configuration share no common trend ($\beta_1 = -0.022$ and $-0.195$), and, with twelve AUC slopes tested across DermaMNIST and BreastMNIST, a single rejection at $\alpha = 0.05$ is compatible with the expected false-positive rate; it would not survive a Bonferroni correction for these twelve tests ($0.05/12 \approx 0.004$).

The contrast between TissueMNIST and the other two datasets has two complementary sources. The first is statistical power. Since every fit uses the same number of observations, the difference does not stem from the number of runs but from the run-to-run dispersion of the metrics, which determines the standard error of the slope, $\mathrm{SE}(\hat{\beta}_1) = \hat{\sigma} / \sqrt{\sum_{i}(x_i - \bar{x})^2} = \hat{\sigma}/\sqrt{150}$, where $x_i = \log_2 S_i$ and $\hat{\sigma}$ is the residual standard deviation. This dispersion is in turn governed by dataset size. With only $156$ test images in BreastMNIST, a single prediction shifts the accuracy by $0.64$ percentage points, against $0.05$ for the $2{,}005$ test images of DermaMNIST and $0.002$ for the $47{,}280$ test images of TissueMNIST, so small differences between independently trained models translate into large metric fluctuations; the correspondingly smaller training sets ($546$ and $7{,}007$ versus $165{,}466$ images) further increase the variability of the trained models themselves. Accordingly, the AUC standard deviations in Tables~\ref{tab:auc_stride} and~\ref{tab:auc_filterstride} range from $0.05$--$0.17$ on TissueMNIST to $0.18$--$0.32$ on DermaMNIST and $1.41$--$3.97$ on BreastMNIST, yielding slope standard errors of $0.007$--$0.009$, $0.020$--$0.022$ and $0.170$--$0.242$, respectively (Table~\ref{tab:stride_regression}). On BreastMNIST, a slope of the size observed on TissueMNIST would therefore correspond to $|t_{118}| < 0.5$, and detecting a linear trend with $80\%$ power at $\alpha = 0.05$ would require $|\beta_1| \approx (z_{0.975} + z_{0.80})\,\mathrm{SE} \approx 2.8\,\mathrm{SE}$, i.e., $0.48$--$0.68$ percentage points per doubling of $S$, about seven to twenty times the TissueMNIST effect. The absence of significance on BreastMNIST thus reflects insufficient power and cannot be taken as evidence that Q-Stride has no effect on this dataset.

The second source is the intrinsic structure of each dataset, and it is decisive for DermaMNIST. Here the slope standard error is only $2.4$--$3.4$ times that of TissueMNIST, so a trend as large as the largest TissueMNIST slopes would be detected with about $80\%$ power ($2.8\,\mathrm{SE} \approx 0.06$ percentage points per doubling), yet the estimated slopes are close to zero and of inconsistent sign ($-0.007 \leq \beta_1 \leq +0.027$). The lack of significance on DermaMNIST therefore points to a flat, or at most weak, response to the stride rather than to a lack of power alone. This contrast is consistent with the morphological hypothesis of Section~\ref{subsec:combined}, under which additional channel capacity helps only when the classification-relevant variance is distributed across many embedding dimensions, as for the globally periodic textures of TissueMNIST, but not for the spatially concentrated lesions of DermaMNIST. It is equally consistent with a simpler explanation: TissueMNIST has more than twenty times as many training images as DermaMNIST, and larger training sets can exploit additional model capacity. Since the three datasets differ in both morphology and size, the two explanations cannot be separated here. For BreastMNIST, given the power limitation above, the present data can neither confirm nor rule out a trend. In every case, the Classical variant follows the same pattern as the quantum ones, so the stride effect reflects the widening of the classical projections rather than a contribution of the quantum layer.

\begin{table*}[]
    \centering
    \caption{Mean $\pm$ std (30 runs) test AUC (\%) comparing the effect of Attention-Based Patch Filtering. Columns contrast two conditions ({Base}: all patches; {Filter}: top-$k$ salient patches with $k=24$ plus the class token, halving sequence length). Q-Stride is fixed at $S=1$.
    \vspace{17pt}}
    \label{tab:placeholder}
    \begin{tabular}{lcccccc}
    \toprule
    \textbf{Attn} & \multicolumn{3}{c}{{Base}} & \multicolumn{3}{c}{{Filter}} \\
    \cmidrule(lr){2-4} \cmidrule(lr){5-7}
    \textbf{Arch} & Classical & Quantum & QuantumT$_q$ & Classical & Quantum & QuantumT$_q$ \\
    \midrule
    Derma & $91.84 \pm 0.27$ & $91.89 \pm 0.29$ & $91.92 \pm 0.18$ & $91.96 \pm 0.23$ & $91.99 \pm 0.24$ & $91.92 \pm 0.22$ \\
    Breast & $79.15 \pm 2.59$ & $78.80 \pm 1.94$ & $78.96 \pm 2.59$ & $79.07 \pm 1.41$ & $78.67 \pm 2.14$ & $79.92 \pm 3.30$ \\
    Tissue & $90.28 \pm 0.08$ & $90.26 \pm 0.11$ & $90.30 \pm 0.08$ & $90.02 \pm 0.12$ & $89.95 \pm 0.17$ & $90.00 \pm 0.11$ \\
    \bottomrule
    \end{tabular}
    \vspace{15pt}
\end{table*}
\begin{table*}[]
    \centering
    \caption{Mean $\pm$ std (30 runs) test AUC (\%) for Q-Stride parallelization at $S \in \{1,2,4,8\}$ (upper panel: $S{=}1,2$; lower: $S{=}4,8$). Patch filtering is disabled. $^{\downarrow}$: significantly below the Classical variant at the same stride (Section~\ref{sec:results}).}
    \label{tab:auc_stride}
    \begin{tabular}{lcccccc}
    \toprule
    \textbf{Stride} & \multicolumn{3}{c}{{1}} & \multicolumn{3}{c}{{2}} \\
    \cmidrule(lr){2-4} \cmidrule(lr){5-7}
    \textbf{Arch} & Classical & Quantum & QuantumT$_q$ & Classical & Quantum & QuantumT$_q$ \\
    \midrule
    Derma  & $91.84 \pm 0.27$ & $91.89 \pm 0.29$& $91.92 \pm 0.18$& $91.92 \pm 0.26$ & $91.83 \pm 0.30$& $91.83 \pm 0.29$  \\
    Breast & $79.15 \pm 2.59$ & $78.80 \pm 1.94$ & $78.96 \pm 2.59$ & $79.27 \pm 2.33$ & $79.91 \pm 2.89$ & $79.07 \pm 2.20$ \\
    Tissue & $90.28 \pm 0.08$ & $90.26 \pm 0.11$ & $90.30 \pm 0.08$ & $90.35 \pm 0.09$ & $90.34 \pm 0.07$ & $90.36 \pm 0.10$ \\
    \midrule
    \midrule
    \textbf{Stride} & \multicolumn{3}{c}{{4}} & \multicolumn{3}{c}{{8}} \\
    \cmidrule(lr){2-4} \cmidrule(lr){5-7}
    \textbf{Arch} & Classical & Quantum & QuantumT$_q$ & Classical & Quantum & QuantumT$_q$ \\
    \midrule
    Derma  & $91.92 \pm 0.29$ & $91.82 \pm 0.29$& $91.83 \pm 0.32$ & $91.93 \pm 0.25$& $91.87 \pm 0.18$ & $91.90 \pm 0.20$ \\
    Breast & $80.93 \pm 2.26$ & $79.15 \pm 2.63$ & $79.04 \pm 1.69^{\downarrow}$ & $78.81 \pm 2.29$ & $78.77 \pm 3.97$ & $79.58 \pm 1.78$ \\
    Tissue & $90.41 \pm 0.10$ & $90.39 \pm 0.05$ & $90.41\pm 0.06$ & $90.47 \pm 0.08$ & $90.39 \pm 0.07^{\downarrow}$ & $90.40 \pm 0.12$ \\
    \bottomrule
    \end{tabular}
    \vspace{15pt}
\end{table*}
\begin{table*}[]
    \centering
    \caption{Mean $\pm$ std (30 runs) test AUC (\%) for the Combined Approach (filtering + Q-Stride, $4{\times}3$ factorial). Attention filtering is active in all entries. Comparable to Table~\ref{tab:placeholder} ($S{=}1$, filter only) and Table~\ref{tab:auc_stride} (stride only, no filter). $^{\downarrow}$: significantly below the Classical variant at the same stride (Section~\ref{sec:results}).}
    \label{tab:auc_filterstride}
    \begin{tabular}{lcccccc}
    \toprule
    \textbf{Stride} & \multicolumn{3}{c}{{1}} & \multicolumn{3}{c}{{2}} \\
    \cmidrule(lr){2-4} \cmidrule(lr){5-7}
    \textbf{Arch} & Classical & Quantum & QuantumT$_q$ & Classical & Quantum & QuantumT$_q$ \\
    \midrule
    Derma  & $91.96 \pm 0.23$ & $91.99 \pm 0.24$ & $91.92 \pm 0.22$ & $91.97 \pm 0.25$ & $91.87 \pm 0.27$ & $91.99 \pm 0.24$ \\
    Breast & $79.07 \pm 1.41$ & $78.67 \pm 2.14$ & $79.92 \pm 3.30$ & $79.32 \pm 3.24$ & $78.29 \pm 2.29$ & $79.07 \pm 2.20$ \\
    Tissue & $90.02 \pm 0.12$ & $89.95 \pm 0.17$ & $90.00 \pm 0.11$ & $90.07 \pm 0.08$ & $89.99 \pm 0.09^{\downarrow}$ & $90.05 \pm 0.06$ \\
    \midrule
    \midrule
    \textbf{Stride} & \multicolumn{3}{c}{{4}} & \multicolumn{3}{c}{{8}} \\
    \cmidrule(lr){2-4} \cmidrule(lr){5-7}
    \textbf{Arch} & Classical & Quantum & QuantumT$_q$ & Classical & Quantum & QuantumT$_q$ \\
    \midrule
    Derma  & $91.96 \pm 0.27$ & $91.96 \pm 0.29$ & $91.99 \pm 0.32$ & $91.97 \pm 0.24$ & $91.97 \pm 0.23$ & $91.91 \pm 0.25$ \\
    Breast & $79.43 \pm 2.71$ & $79.02 \pm 1.48$ & $79.07 \pm 2.12$ & $78.96 \pm 1.41$ & $79.95 \pm 2.40$ & $79.27 \pm 2.96$ \\
    Tissue & $90.12 \pm 0.11$ & $90.10 \pm 0.05$ & $90.14 \pm 0.14$ & $90.17 \pm 0.10$ & $90.14 \pm 0.08$ & $90.16 \pm 0.09$ \\
    \bottomrule
    \end{tabular}
    \vspace{15pt}
\end{table*}

\begin{table*}[]
    \centering
    \caption{Least-squares fits of $y = \beta_0 + \beta_1 \log_2 S$ (Eq.~(\ref{eq:stride_regression})) to the test AUC (\%) for the Q-Stride and Combined Approach experiments ($S \in \{1,2,4,8\}$, $30$ runs per stride, $n = 120$ per fit). For each fit, the slope $\beta_1$ (percentage points per doubling of $S$) is given with its standard error in parentheses, together with the $t$-statistic for $H_0\colon \beta_1 = 0$ ($118$ degrees of freedom), the coefficient of determination $R^2$ and the two-sided $p$-value. $^{*}p < 0.05$, $^{**}p < 0.01$, $^{***}p < 0.005$; statistically significant slopes and $p$-values are shown in bold.}
    \label{tab:stride_regression}
    \small
    \setlength{\tabcolsep}{4pt}
    \begin{tabular}{llcccccccc}
    \toprule
    & & \multicolumn{4}{c}{{Q-Stride}} & \multicolumn{4}{c}{{Combined}} \\
    \cmidrule(lr){3-6} \cmidrule(lr){7-10}
    \textbf{Dataset} & \textbf{Arch} & $\beta_1$ (SE) & $t_{118}$ & $R^2$ & $p$ & $\beta_1$ (SE) & $t_{118}$ & $R^2$ & $p$ \\
\midrule
\multicolumn{10}{l}{\textit{AUC}} \\
\midrule
    \multirow{3}{*}{Derma} & Classical & $+0.027\,(0.022)$ & $1.24$ & $0.013$ & $0.217$ & $+0.002\,(0.020)$ & $0.10$ & $0.000$ & $0.921$ \\
     & Quantum & $-0.007\,(0.022)$ & $-0.32$ & $0.001$ & $0.750$ & $+0.003\,(0.021)$ & $0.14$ & $0.000$ & $0.888$ \\
     & QuantumT$_q$ & $-0.006\,(0.021)$ & $-0.29$ & $0.001$ & $0.774$ & $-0.003\,(0.021)$ & $-0.14$ & $0.000$ & $0.888$ \\
    \midrule
    \multirow{3}{*}{Breast} & Classical & $+0.064\,(0.203)$ & $0.31$ & $0.001$ & $0.754$ & $-0.022\,(0.190)$ & $-0.12$ & $0.000$ & $0.908$ \\
     & Quantum & $-0.085\,(0.242)$ & $-0.35$ & $0.001$ & $0.726$ & $\boldsymbol{+0.457}^{**}\,\boldsymbol{(0.173)}$ & $2.64$ & $0.056$ & $\boldsymbol{0.009}$ \\
     & QuantumT$_q$ & $+0.183\,(0.170)$ & $1.08$ & $0.010$ & $0.284$ & $-0.195\,(0.219)$ & $-0.89$ & $0.007$ & $0.375$ \\
    \midrule
    \multirow{3}{*}{Tissue} & Classical & $\boldsymbol{+0.063}^{***}\,\boldsymbol{(0.007)}$ & $8.85$ & $0.399$ & $\boldsymbol{<0.001}$ & $\boldsymbol{+0.050}^{***}\,\boldsymbol{(0.008)}$ & $5.96$ & $0.232$ & $\boldsymbol{<0.001}$ \\
     & Quantum & $\boldsymbol{+0.044}^{***}\,\boldsymbol{(0.007)}$ & $6.73$ & $0.277$ & $\boldsymbol{<0.001}$ & $\boldsymbol{+0.068}^{***}\,\boldsymbol{(0.009)}$ & $7.76$ & $0.338$ & $\boldsymbol{<0.001}$ \\
     & QuantumT$_q$ & $\boldsymbol{+0.035}^{***}\,\boldsymbol{(0.008)}$ & $4.57$ & $0.150$ & $\boldsymbol{<0.001}$ & $\boldsymbol{+0.057}^{***}\,\boldsymbol{(0.009)}$ & $6.69$ & $0.275$ & $\boldsymbol{<0.001}$ \\
    \bottomrule
    \end{tabular}
    \vspace{15pt}
\end{table*}

\section{Conclusions and future work}\label{sec:conclusion}
In this work, we have evaluated the substitution of the feed-forward hidden layer of a Vision Transformer by a VQC on three MedMNIST benchmarks, comparing every hybrid configuration with a classical counterpart of the same architecture over $30$ independent runs. Under these matched conditions, shallow VQCs match the classical layer in almost every configuration and never significantly exceed it. The circuit itself, however, contributes little: on DermaMNIST and TissueMNIST, circuits without trainable parameters come within half an AUC point of the best ansatz, two trainable rotation layers suffice to match the linear layer on TissueMNIST, and entangling layers bring no measurable benefit on any dataset, which indicates that the classical projections surrounding the circuit carry most of the learning.

Our evaluation of structural modifications has shown that each intervention acts in the same way on the classical and quantum variants.
Attention-Based Patch Filtering halves the number of tokens, and hence of circuit evaluations, at no measurable cost on DermaMNIST and BreastMNIST, but lowers the AUC on TissueMNIST by about $0.3$ points.

Q-Stride Parallelization has improved the AUC on TissueMNIST by $0.035$--$0.068$ points per doubling of the stride, with no significant trend on the other two datasets. Since the classical variant gains comparably, the improvement stems from the widened classical projection rather than from the quantum layer: Q-Stride is best understood as a way of widening the classical bottleneck while keeping each circuit at $d$ qubits. The absolute gains are modest at this $28{\times}28$ proof-of-concept scale, and whether Q-Stride remains beneficial in larger-scale settings, and whether a quantum contribution emerges there, are open empirical questions that warrant dedicated study.

The Combined Approach behaves approximately as the sum of both effects: the filtering cost on TissueMNIST is roughly constant across strides, and the upward trend with the stride is preserved.

These dataset-dependent responses are consistent with the hypothesis that filtering suits spatially concentrated signals and additional channel capacity suits globally distributed ones, but three datasets that also differ in size by more than two orders of magnitude cannot establish it. Overall, our results support shallow VQCs as drop-in replacements for classical layers under NISQ constraints, while showing that, at the scales studied, the benefits of the proposed modifications are classical. Establishing a genuine quantum contribution will require larger circuits, datasets selected in advance and classical controls of matched width.

Our empirical evaluations were inherently constrained by the computational overhead of simulating quantum circuits (via PennyLane) on classical hardware, which restricted the study to small backbones, at most $6$ qubits per circuit and $28{\times}28$ images. Consequently, the predictive performance observed on the MedMNIST benchmarks serves as a structural proof-of-concept rather than an upper bound of the model's capability. In addition, the circuits have been simulated without noise, the morphological hypotheses rest on three datasets that also differ in size, and only the mean and standard deviation of each configuration were retained, which suffices for the tests reported here but precludes non-parametric analyzes and checks of the Normality assumption. 

Moving forward, several avenues should be explored to establish whether these hybrid architectures can deliver their theoretical advantages:

\begin{itemize}
    \item {Deployment on Specialized Hybrid Hardware:} The current Q-Stride architecture minimizes circuit depth to remain viable within classical simulators. Future work must transition this parallelized routing framework onto specialized, physical quantum-classical hybrid hardware. Evaluating the end-to-end latency and parameter efficiency on real NISQ devices will be crucial for determining true operational viability.
    \item {Exploration of Causal Inference:} While this study has focused on standard classification metrics, the mapping of high-dimensional classical slices into expanded quantum Hilbert spaces offers unexplored potential for non-linear feature correlation. Future research should investigate whether the entangling operations within the Q-Stride branches can be leveraged for causal inference, moving beyond spatial correlation to model underlying pathological mechanisms in complex medical imagery.
    \item {High-Resolution Scaling:} Building upon the performance trajectory observed in the TissueMNIST dataset, the Q-Stride architecture should be tested on larger, high-resolution benchmarks and with wider circuits, always against a classical control of matched width, to establish whether a quantum contribution emerges beyond the classical capacity added by the stride.
    \item {Testing the Morphology Hypothesis:} The dataset-dependent effects of filtering and Q-Stride should be tested on datasets selected before running the experiments, or through controlled manipulations of the spatial concentration of the signal within a single dataset, so that morphology can be separated from dataset size.
\end{itemize}

\backmatter
\newpage

\section*{Acknowledgments}
This work has been partially supported by the Valencian Government Grant No. CIAICO/2024/111.

\bibliography{sn-bibliography}

@inproceedings{Rao2021,
  title     = {DynamicViT: Efficient Vision Transformers with Dynamic Token Sparsification},
  author    = {Rao, Yongming and Zhao, Wenliang and Liu, Benlin and Lu, Jiwen and Zhou, Jie and Hsieh, Cho-Jui},
  booktitle = {Advances in Neural Information Processing Systems},
  volume    = {34},
  pages     = {13937--13949},
  year      = {2021}
}

@article{Henderson2020,
  author  = {Henderson, Maxwell and Shakya, Samriddhi and Pradhan, Shashindra and Cook, Tristan},
  title   = {Quanvolutional neural networks: powering image recognition with quantum circuits},
  journal = {Quantum Machine Intelligence},
  year    = {2020},
  volume  = {2},
  doi     = {10.1007/s42484-020-00012-y}
}

@article{Cerezo2025,
  author  = {Cerezo, M. and Larocca, M. and García-Martín, D. and others},
  title   = {Does provable absence of barren plateaus imply classical simulability?},
  journal = {Nature Communications},
  year    = {2025},
  volume  = {16},
  pages   = {7907},
  doi     = {10.1038/s41467-025-63099-6}
}

@article{Cherrat2024,
  author  = {Cherrat, E. A. and Kerenidis, I. and Mathur, N. and others},
  title   = {Quantum Vision Transformers},
  journal = {Quantum},
  year    = {2024},
  volume  = {8},
  pages   = {1265},
  doi     = {10.22331/q-2024-02-22-1265}
}

@inproceedings{vaswani2017attention,
  author    = {Vaswani, Ashish and Shazeer, Noam and Parmar, Niki and Uszkoreit, Jakob and Jones, Llion and Gomez, Aidan N and Kaiser, {\L}ukasz and Polosukhin, Illia},
  title     = {Attention is All you Need},
  booktitle = {Advances in Neural Information Processing Systems},
  volume    = {30},
  year      = {2017}
}

@inproceedings{Dosovitskiy2021,
  author    = {Dosovitskiy, Alexey and Beyer, Lucas and Kolesnikov, Alexander and Weissenborn, Dirk and Zhai, Xiaohua and Unterthiner, Thomas and Dehghani, Mostafa and Minderer, Matthias and Heigold, Georg and Gelly, Sylvain and Uszkoreit, Jakob and Houlsby, Neil},
  title     = {An Image is Worth 16x16 Words: Transformers for Image Recognition at Scale},
  booktitle = {International Conference on Learning Representations},
  year      = {2021},
  url       = {https://openreview.net/forum?id=YicbFdNTTy}
}

@article{Preskill2018,
  author  = {Preskill, John},
  title   = {Quantum Computing in the {NISQ} Era and Beyond},
  journal = {Quantum},
  year    = {2018},
  volume  = {2},
  pages   = {79},
  doi     = {10.22331/q-2018-08-06-79}
}

@article{Cerezo2021,
  author  = {Cerezo, M. and Arrasmith, A. and Babbush, R. and Benjamin, S. C. and Endo, S. and Fujii, K. and McClean, J. R. and Mitarai, K. and Yuan, X. and Cincio, L. and Coles, P. J.},
  title   = {Variational quantum algorithms},
  journal = {Nature Reviews Physics},
  year    = {2021},
  volume  = {3},
  pages   = {625--644},
  doi     = {10.1038/s42254-021-00348-9}
}

@article{Biamonte2017,
  author  = {Biamonte, Jacob and Wittek, Peter and Pancotti, Nicola and Rebentrost, Patrick and Wiebe, Nathan and Lloyd, Seth},
  title   = {Quantum machine learning},
  journal = {Nature},
  year    = {2017},
  volume  = {549},
  number  = {7671},
  pages   = {195--202},
  doi     = {10.1038/nature23474}
}

@article{Bergholm2018,
  author  = {Bergholm, Ville and Izaac, Josh and Schuld, Maria and Gogolin, Christian and Ahmed, Shahnawaz and Ajith, Vishnu and Killoran, Nathan},
  title   = {{PennyLane}: Automatic differentiation of hybrid quantum-classical computations},
  journal = {arXiv preprint arXiv:1811.04968},
  year    = {2018},
  url     = {https://arxiv.org/abs/1811.04968}
}

@article{McClean2018,
  author  = {McClean, Jarrod R. and Boixo, Sergio and Smelyanskiy, Vadim N. and Babbush, Ryan and Neven, Hartmut},
  title   = {Barren plateaus in quantum neural network training landscapes},
  journal = {Nature Communications},
  year    = {2018},
  volume  = {9},
  pages   = {4812},
  doi     = {10.1038/s41467-018-07090-4}
}

@article{MedMNIST2023,
  author  = {Yang, Jiancheng and Shi, Rui and Wei, Donglai and Liu, Zequan and Zhao, Lin and Ke, Bilian and Pfister, Hanspeter and Ni, Bingbing},
  title   = {{MedMNIST} v2 -- A Large-Scale Lightweight Benchmark for {2D} and {3D} Biomedical Image Classification},
  journal = {Scientific Data},
  year    = {2023},
  volume  = {10},
  pages   = {41},
  doi     = {10.1038/s41597-022-01721-8}
}

@InProceedings{Touvron2021,
  title = 	 {Training data-efficient image transformers \&; distillation through attention},
  author =       {Touvron, Hugo and Cord, Matthieu and Douze, Matthijs and Massa, Francisco and Sablayrolles, Alexandre and Jegou, Herve},
  booktitle = 	 {Proceedings of the 38th International Conference on Machine Learning},
  pages = 	 {10347--10357},
  year = 	 {2021},
  editor = 	 {Meila, Marina and Zhang, Tong},
  volume = 	 {139},
  series = 	 {Proceedings of Machine Learning Research}}

@article{Landman2022,
  author  = {Landman, Jonas and Mathur, Natansh and Li, Yun Yvonna and Strahm, Martin and Kazdaghli, Skander and Prakash, Anupam and Kerenidis, Iordanis},
  title   = {Quantum Methods for Neural Networks and Application to Medical Image Classification},
  journal = {Quantum},
  year    = {2022},
  volume  = {6},
  pages   = {881},
  doi     = {10.22331/q-2022-12-22-881}
}

@article{Han2023,
  author  = {Han, Kai and Wang, Yunhe and Chen, Hanting and Chen, Xinghao and Guo, Jianyuan and Liu, Zhenhua and Tang, Yehui and Xiao, An and Xu, Chunjing and Xu, Yixing and Yang, Zhaohui and Zhang, Yiman and Tao, Dacheng},
  title   = {A Survey on Vision Transformer},
  journal = {IEEE Transactions on Pattern Analysis and Machine Intelligence},
  year    = {2023},
  volume  = {45},
  number  = {1},
  pages   = {87--110},
  doi     = {10.1109/TPAMI.2022.3152247}
}

@article{Schuld2019,
  author  = {Schuld, Maria and Killoran, Nathan},
  title   = {Quantum Machine Learning in Feature {Hilbert} Spaces},
  journal = {Physical Review Letters},
  year    = {2019},
  volume  = {122},
  number  = {4},
  pages   = {040504},
  doi     = {10.1103/PhysRevLett.122.040504}
}

@article{Havlicek2019,
  author  = {Havl{\'\i}{\v{c}}ek, Vojt{\v{e}}ch and C{\'o}rcoles, Antonio D. and Temme, Kristan and Harrow, Aram W. and Kandala, Abhinav and Chow, Jerry M. and Gambetta, Jay M.},
  title   = {Supervised learning with quantum-enhanced feature spaces},
  journal = {Nature},
  year    = {2019},
  volume  = {567},
  number  = {7747},
  pages   = {209--212},
  doi     = {10.1038/s41586-019-0980-2}
}

@article{PeralGarcia2024,
  author  = {Peral-Garc{\'\i}a, David and Cruz-Benito, Juan and Garc{\'\i}a-Pe{\~n}alvo, Francisco Jos{\'e}},
  title   = {Systematic literature review: Quantum machine learning and its applications},
  journal = {Computer Science Review},
  year    = {2024},
  volume  = {51},
  pages   = {100619},
  doi     = {10.1016/j.cosrev.2024.100619}
}

@article{Benedetti2019,
  author  = {Benedetti, Marcello and Lloyd, Erika and Sack, Stefan and Fiorentini, Mattia},
  title   = {Parameterized quantum circuits as machine learning models},
  journal = {Quantum Science and Technology},
  year    = {2019},
  volume  = {4},
  number  = {4},
  pages   = {043001},
  doi     = {10.1088/2058-9565/ab4eb5}
}

@article{Cong2019,
  author  = {Cong, Iris and Choi, Soonwon and Lukin, Mikhail D.},
  title   = {Quantum convolutional neural networks},
  journal = {Nature Physics},
  year    = {2019},
  volume  = {15},
  number  = {12},
  pages   = {1273--1278},
  doi     = {10.1038/s41567-019-0648-8}
}

@article{Hur2022,
  author  = {Hur, Tak and Kim, Leeseok and Park, Daniel K.},
  title   = {Quantum convolutional neural network for classical data classification},
  journal = {Quantum Machine Intelligence},
  year    = {2022},
  volume  = {4},
  number  = {1},
  pages   = {3},
  doi     = {10.1007/s42484-021-00061-x}
}

@article{Mari2020,
  author  = {Mari, Andrea and Bromley, Thomas R. and Izaac, Josh and Schuld, Maria and Killoran, Nathan},
  title   = {Transfer learning in hybrid classical-quantum neural networks},
  journal = {Quantum},
  year    = {2020},
  volume  = {4},
  pages   = {340},
  doi     = {10.22331/q-2020-10-09-340}
}

@inproceedings{Chen2022,
  author    = {Chen, Samuel Yen-Chi and Yoo, Shinjae and Fang, Yao-Lung L.},
  title     = {Quantum Long Short-Term Memory},
  booktitle = {ICASSP 2022 -- 2022 IEEE International Conference on Acoustics, Speech and Signal Processing (ICASSP)},
  year      = {2022},
  pages     = {8622--8626},
  doi       = {10.1109/ICASSP43922.2022.9747369}
}

@article{Li2024,
  author  = {Li, Guangxi and Zhao, Xuanqiang and Wang, Xin},
  title   = {Quantum self-attention neural networks for text classification},
  journal = {Science China Information Sciences},
  year    = {2024},
  volume  = {67},
  number  = {4},
  pages   = {142501},
  doi     = {10.1007/s11432-023-3879-7}
}

@article{Shi2025,
  author  = {Shi, Jinjing and Zhao, Ren-Xin and Wang, Wenxuan and Zhang, Shichao and Li, Xuelong},
  title   = {{QSAN}: A Near-Term Achievable Quantum Self-Attention Network},
  journal = {IEEE Transactions on Neural Networks and Learning Systems},
  year    = {2025},
  volume  = {36},
  number  = {8},
  pages   = {13995--14008},
  doi     = {10.1109/TNNLS.2024.3504828}
}

@article{Khatri2024,
  author  = {Khatri, Nikhil and Matos, Gabriel and Coopmans, Luuk and Clark, Stephen},
  title   = {{Quixer}: A Quantum Transformer Model},
  journal = {arXiv preprint arXiv:2406.04305},
  year    = {2024},
  url     = {https://arxiv.org/abs/2406.04305}
}

@article{Zhang2025,
  author  = {Zhang, Hui and Zhao, Qinglin and Zhou, Mengchu and Feng, Li},
  title   = {{HQViT}: Hybrid Quantum Vision Transformer for Image Classification},
  journal = {arXiv preprint arXiv:2504.02730},
  year    = {2025},
  url     = {https://arxiv.org/abs/2504.02730}
}

@article{Chen2026,
  author  = {Chen, Chi-Sheng and Kuo, En-Jui},
  title   = {Quantum Adaptive Self-Attention for quantum {Transformer} models},
  journal = {Quantum Science and Technology},
  year    = {2026},
  volume  = {11},
  number  = {3},
  pages   = {035051},
  doi     = {10.1088/2058-9565/ae8b21}
}

@article{Schuld2020,
  author  = {Schuld, Maria and Bocharov, Alex and Svore, Krysta M. and Wiebe, Nathan},
  title   = {Circuit-centric quantum classifiers},
  journal = {Physical Review A},
  year    = {2020},
  volume  = {101},
  number  = {3},
  pages   = {032308},
  doi     = {10.1103/PhysRevA.101.032308}
}

@article{Schuld2021,
  author  = {Schuld, Maria and Sweke, Ryan and Meyer, Johannes Jakob},
  title   = {Effect of data encoding on the expressive power of variational quantum-machine-learning models},
  journal = {Physical Review A},
  year    = {2021},
  volume  = {103},
  number  = {3},
  pages   = {032430},
  doi     = {10.1103/PhysRevA.103.032430}
}

@article{Sim2019,
  author  = {Sim, Sukin and Johnson, Peter D. and Aspuru-Guzik, Al{\'a}n},
  title   = {Expressibility and Entangling Capability of Parameterized Quantum Circuits for Hybrid Quantum-Classical Algorithms},
  journal = {Advanced Quantum Technologies},
  year    = {2019},
  volume  = {2},
  number  = {12},
  pages   = {1900070},
  doi     = {10.1002/qute.201900070}
}

@inproceedings{Kingma2015,
  author    = {Kingma, Diederik P. and Ba, Jimmy},
  title     = {{Adam}: A Method for Stochastic Optimization},
  booktitle = {International Conference on Learning Representations},
  year      = {2015},
  url       = {https://arxiv.org/abs/1412.6980}
}

\end{document}